\documentclass[twoside,11pt]{article}

\usepackage[preprint]{jmlr2e}
\usepackage{amsmath}
\usepackage{mathtools}
\usepackage{booktabs}
\usepackage{array}
\usepackage{graphicx}
\usepackage[ruled,linesnumbered]{algorithm2e}
\hypersetup{hidelinks}

\ShortHeadings{Lie Generation and Optimal-Depth Representation}{Kuo Gai, Xiayang Li and Shihua Zhang}
\firstpageno{1}

\newcommand{\F}{\mathbb F}
\newcommand{\R}{\mathbb R}
\newcommand{\C}{\mathbb C}
\newcommand{\Mat}{M_d(\F)}
\newcommand{\Span}{\operatorname{span}_{\R}}

\newcommand{\Sym}{\operatorname{Sym}}
\newcommand{\Herm}{\operatorname{Herm}}

\begin{document}

\title{Lie Generation and Optimal-Depth Representation for Unnormalized Linear Attention}
\author{\name Kuo Gai$^{1}$, 
        \name Xiayang Li$^{2,3}$ and
			\name Shihua Zhang$^{2,3,*}$ \\ 
			\addr 
			$^{1}$Shanghai Institute for Mathematics and Interdisciplinary Sciences (SIMIS)\\
			Shanghai 200433, China\\ 
			$^{2}$Academy of Mathematics and Systems Science\\
			Chinese Academy of Sciences\\
			Beijing 100190, China\\
			$^{3}$School of Mathematical Sciences\\
			University of Chinese Academy of Sciences\\
			Beijing 100049, China
			\\ $^*$Email: zsh@amss.ac.cn
		}
\maketitle

\begin{abstract}
A single unnormalized linear-attention head defines a cubic
polynomial map of the input. This raises two questions: which
higher-order Gram-polynomial interactions can be generated by
compositions of such elementary updates, and what is the minimum
attention depth required to represent them exactly? We establish
three results addressing these questions. First, for real or complex
features of dimension $d\geq 2$, we prove that the
formal real Lie algebra generated by unnormalized attention
heads consists of all positive-degree Gram-polynomial
coefficients. This characterization holds even when both
flanking matrices of every generator are restricted to rank
one. Second, we develop an explicit construction that converts
finite radial Lie decompositions into exact multi-head residual
networks. Using auxiliary feature blocks and a linear readout,
the construction represents every map $X\mapsto XP(X^\dagger X)$,
where $X$ is the token-by-feature input matrix and $P$ is a
matrix-valued polynomial in the real coordinates of the Gram
matrix $X^\dagger X$.
Here $\dagger$ denotes transpose for real features and conjugate
transpose for complex features. The maximum Lie-word length controls
the depth, and the decomposition determines explicit width and
head-count bounds. The network parameters are
independent of the token count. Third, we prove a matching
depth lower bound from polynomial-degree growth. Consequently,
for a target of Gram degree $R$ whose highest-degree homogeneous
component induces a nonzero vector field, the minimum attention
depth is
$\lceil\log_3(2R+1)\rceil$. Together, these results provide an algebraic characterization,
an exact constructive representation, and an optimal-depth
theory for unnormalized linear attention.
\end{abstract}


\section{Introduction}\label{sec:introduction}

Attention layers aggregate information across tokens through
data-dependent weights. Since the introduction of the Transformer
\citep{vaswani2017}, considerable effort has gone into making this
operation efficient for long sequences. Linear-attention methods use
feature maps or associative matrix products to avoid forming a full
token-by-token attention matrix
\citep{katharopoulos2020,choromanski2021}.
\citet{schlag2021} relate linearized attention to fast weight
programming, while \citet{yau2025} establish polynomial-time
learnability results for single-layer linear attention through an
expanded feature representation. These computational and learning results motivate a complementary question concerning the algebraic expressivity of linear attention: which
higher-order interactions can repeated attention updates generate,
and how many layers are needed to represent them?

We study unnormalized dot-product attention with linear projections,
which we refer to as unnormalized linear attention. Let $\F=\R$ or $\C$
and let $X\in\F^{N\times d}$ contain $N$ tokens with feature dimension $d$.
Write $G=X^\dagger X$ for the Gram matrix, where $\dagger$ denotes
transpose over $\R$ and conjugate transpose over $\C$. Let
$M_d(\F)=\F^{d\times d}$. Combining the query--key and value--output
projections into the matrices $A$ and $B$, respectively, gives the
attention head
\begin{equation}
    F_{A,B}(X)=XAGB,
    \qquad A,B\in M_d(\F).
    \label{eq:intro-head}
\end{equation}
A residual update adds this head to its input. The head coefficient
$AGB$ is linear in $G$, while the head itself is cubic in $X$. Although composing attention updates can increase the polynomial degree, degree growth alone does not determine which matrix-valued Gram-polynomial coefficients are algebraically accessible to the architecture. To study the
order-sensitive component of residual composition, let $U$ and $V$
be two attention-head vector fields on $\F^{N\times d}$. Let $h\in\R$
be a step size and $\mathrm{Id}$ the identity on $\F^{N\times d}$.
The residual updates
\(R_U^h=\mathrm{Id}+hU\) and \(R_V^h=\mathrm{Id}+hV\)
satisfy, for each fixed $X$ as $h\to0$,
\[
(R_V^h \circ R_U^h)(X) - (R_U^h \circ R_V^h)(X)
= h^2[U,V](X) + O(h^3),
\]
where the vector-field Lie bracket is defined by
\[
[U,V](X)
= DV(X)[U(X)] - DU(X)[V(X)].
\]
Here $DV(X)[Z]$ denotes the directional derivative of $V$ at $X$
along $Z\in\F^{N\times d}$, taken in real coordinates.
This leads to a precise algebraic question: does the Lie algebra generated by cubic attention heads contain every positive-degree Gram-polynomial coefficient, or are there coefficient directions that cannot be generated? A second, complementary question is quantitative: what is the minimum number of attention layers required to evaluate a prescribed Gram-polynomial field exactly?

The Gram matrix provides a natural invariant representation of the
model's token-space symmetry. Every attention head $F$ is equivariant
under orthogonal or unitary matrices $T\in\F^{N\times N}$ acting on
the token dimension. With $I_N$ the $N\times N$ identity matrix, this means
\begin{equation}
    F(TX)=TF(X),\qquad T^\dagger T=I_N.
    \label{eq:intro-equivariance}
\end{equation}
This symmetry is stronger than permutation equivariance: it includes arbitrary orthogonal or unitary transformations of the token space.
For any field $F:\F^{N\times d}\to\F^{N\times d}$ satisfying this
condition, $F(X)$ lies in the column space of $X$, and its
matrix-valued coefficients can be chosen to depend only on the
Gram matrix. Thus $F(X)=XH(X^\dagger X)$ for a function $H$ from
the attainable Gram matrices to $M_d(\F)$.
For an integer $R\geq0$, suppose $H$ admits a $C^{R+1}$ extension to
an open neighborhood of the origin in the full real vector space of
symmetric or Hermitian matrices. Its Taylor polynomial $T_R$ through
degree $R$ satisfies
\[
F(X)=XT_R(X^\dagger X)+O(\|X\|^{2R+3})
\qquad (X\to0).
\]
When $H(0)=0$, this polynomial has only positive Gram degrees.
Thus, Gram-polynomial maps provide a natural finite-order class of
interaction targets. The smooth extension is an additional
assumption; equivariance alone gives the Gram representation.

Several complementary perspectives have been developed to study the
expressive power of attention architectures. Universal approximation
results characterize the ability of Transformers to represent broad
classes of sequence-to-sequence functions \citep{yun2020}, while
subsequent work investigates the role of depth and width through
separation rank and embedding-rank constraints
\citep{levine2020,wies2021}. Polynomial representations provide a
more explicit description of attention-generated interactions:
\citet{cohenkarlik2026} analyze the polynomial expressivity of selective state-space layers and establish expressivity comparisons with linear attention, while \citet{zhang2025} introduce
higher-order linear attention for causal streaming computation.
Lie-algebraic methods offer another perspective on the composition
of nonlinear updates, connecting the expressivity of deep residual
networks and sequence models to controllability and Lie algebra
extensions \citep{tabuada2021,li2024,cheng2025,heo2026}.
More recently, \citet{marcotte2026} establish universal
interpolation results for residual softmax attention using frozen
random attention blocks. These works provide complementary
foundations for understanding attention expressivity, polynomial
structure, and depth. In contrast, we study the full parameterized
family of unnormalized linear-attention heads and characterize the
complete graded Lie algebra generated by their associated
vector fields. We further establish exact representations of
arbitrary matrix-valued Gram-polynomial maps and determine the
minimum attention depth required for their realization.

\begin{figure}[t]
  \centering
  \includegraphics[width=\textwidth]
    {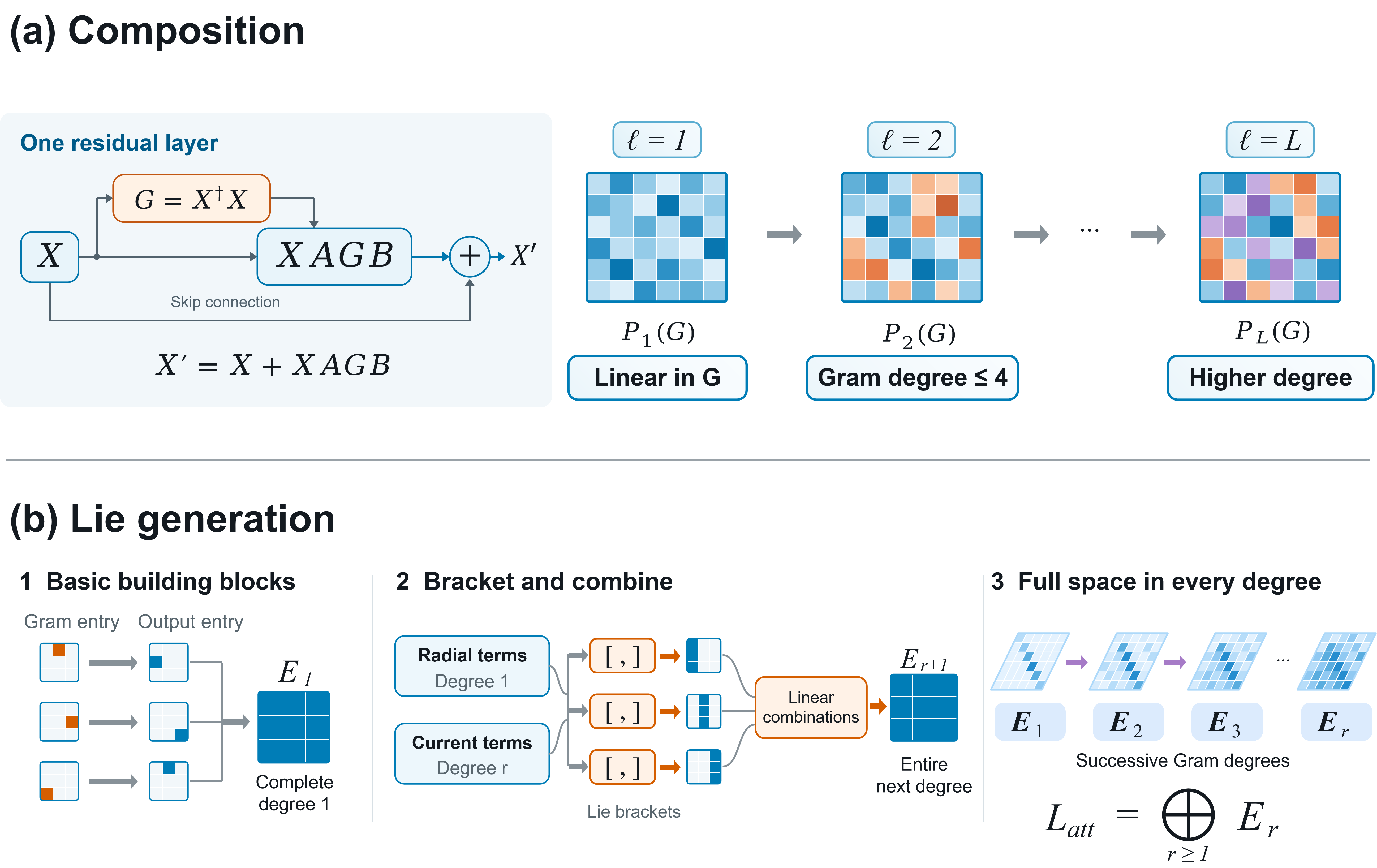}
\caption[Composition and complete Lie generation
in unnormalized linear attention]{%
\textbf{Composition and complete Lie generation
in unnormalized linear attention.}
\textbf{(a)} Each attention head has a coefficient
linear in the Gram matrix $G=X^\dagger X$.
Repeated residual composition produces higher-degree
Gram-polynomial coefficients.
\textbf{(b)} Rank-one heads span the full degree-one
coefficient space $E_1$.
For $d\geq2$, real linear combinations of Lie brackets
between radial degree-one coefficients and elements
of $E_r$ span the entire next-degree space $E_{r+1}$.
Iterating this construction generates every
positive-degree homogeneous coefficient space.
All spaces and spans are understood over $\mathbb R$,
including for complex features.
}
  \label{fig:attention-overview}
\end{figure}

\paragraph{Complete Lie-algebraic generation.}
Our first result characterizes the formal Lie algebra generated
by the full family of unnormalized attention heads. Denote this
algebra by $\mathfrak L^{\mathrm{att}}$, and let $E_r$ be the real
vector space of matrix-valued homogeneous polynomial coefficients
of degree $r$ in the real coordinates of $G$. For $d\geq 2$, we prove that
\begin{equation}
    \mathfrak L^{\mathrm{att}}
    =
    \bigoplus_{r\geq 1}E_r.
    \label{eq:intro:lie-generation}
\end{equation}
Thus, although individual attention heads generate only
degree-one Gram coefficients, iterated Lie brackets generate
every positive-degree homogeneous coefficient. The result holds
over both real and complex feature spaces, and remains valid
when both flanking matrices of each generating head are
restricted to rank one. The proof rests on two ingredients:
rank-one heads span the entire degree-one coefficient space,
and radial Lie brackets provide a surjective degree-raising
operation from $E_r$ to $E_{r+1}$.
This establishes the complete graded algebraic structure of
the attention-generated vector fields. Figure~\ref{fig:attention-overview} summarizes how residual
composition increases the Gram degree and how radial Lie
brackets generate every positive-degree homogeneous
coefficient space.

\paragraph{Exact constructive representation.}
Our second result converts the algebraic generation theorem into
an exact finite-network construction. The key step is to express
each positive-degree homogeneous coefficient as a finite linear
combination of radial Lie words. We then derive an explicit
polynomial formula for each such word and evaluate its scalar
polynomial factors in auxiliary feature blocks using rank-one
attention heads.

More precisely, let $P$ be a matrix-valued Gram polynomial with
constant coefficient $C_0=P(0)$. Suppose its positive-degree part is
expressed using $J\geq1$ radial Lie words. For $1\leq j\leq J$, let
$W_{r_j}^{(j)}$ be the $j$th word of length $r_j$ and let $a_j\in\R$
be its weight. Section~\ref{subsec:rl-words} defines these words
recursively. With total word length $S$ and maximum word length $R_*$,
the decomposition reads
\begin{equation}
    P=C_0+\sum_{j=1}^{J}a_j W_{r_j}^{(j)},
    \qquad
    S=\sum_{j=1}^{J}r_j,
    \qquad
    R_*=\max_{1\leq j\leq J}r_j.
    \label{eq:intro:radial-decomposition}
\end{equation}
We construct a multi-head residual network $\mathcal N$ with
rank-one heads and a linear readout that satisfies
\begin{equation}
    \mathcal{N}(X)=XP(X^\dagger X)
\end{equation}
for every input $X\in\mathbb{F}^{N\times d}$ and every
$N\geq 1$. Its attention depth $L$, hidden width $D$, and total head
count $H_{\mathrm{total}}$ satisfy
\begin{equation}
    L\leq\left\lceil\log_3(2R_*+1)\right\rceil,
    \qquad
    D=d(1+2S),
    \qquad
    H_{\mathrm{total}}\leq d^2(3S-2J).
\end{equation}
In particular, the network parameters are independent of the
token count. The Lie-algebraic decomposition establishes the
algebraic completeness of the target class, whereas the exact
network realization is obtained by directly evaluating the
resulting polynomial expressions in auxiliary feature blocks,
rather than by approximating Lie flows through finite
compositions of residual updates.

\paragraph{Optimal attention depth.}
Our third result establishes a matching lower bound on the
attention depth required for exact representation. Every
multi-head residual attention layer is cubic in its incoming
state. Consequently, a network with $L$ attention layers has
polynomial degree at most $3^L$ in the input coordinates.
On the other hand, let $P$ have Gram degree $R$ and denote its
highest-degree homogeneous component by $P_R$. If $P_R$ induces a
nonzero vector field, then the target map $X\mapsto XP(X^\dagger X)$ has
state degree exactly $2R+1$. Therefore, every exact
representation must satisfy
\begin{equation}
    L\geq
    \left\lceil\log_3(2R+1)\right\rceil.
\end{equation}
The construction attains this lower bound, so the minimum attention
depth is
\begin{equation}
    L_{\min}=
    \left\lceil\log_3(2R+1)\right\rceil
    \label{eq:intro:optimal-depth}
\end{equation}
When $N\geq d$, every nonzero formal highest-degree coefficient
induces a nonzero realized vector field, so the formula applies
to every nonconstant target of formal Gram degree $R$.
For $N<d$, the lower bound is instead determined by the
highest-degree component that survives evaluation on the
rank-constrained Gram matrices.
The minimum is taken over networks of arbitrary finite width
and head count; no width or head-count optimality is asserted.

Our results characterize the algebraic generation, exact
realization, and depth complexity of polynomial interactions
under unnormalized linear attention. The scope of the analysis
is restricted to unnormalized dot-product attention with linear
projections; softmax normalization, masks, positional terms,
nonidentity kernel features, and nonlinear feed-forward blocks
are outside the model considered here. Section~\ref{sec:model} defines the architecture,
coefficient spaces, bracket convention, and Gram representation.
Section~\ref{sec:structure} states the structural results, and
Section~\ref{sec:proof} proves them.
Section~\ref{sec:finite-depth} develops the exact representation
and establishes its depth optimality. Section~\ref{sec:experiments} presents constructive verification and training experiments. Section~\ref{sec:related-work} discusses related work, and Section~\ref{sec:conclusion} concludes with implications and remaining resource questions.

\section{Model and Notion of Expressivity}
\label{sec:model}

This section fixes the attention model, coefficient spaces, and
bracket convention. It also explains token equivariance and the
distinction between formal coefficients and realized vector fields.

\subsection{Unnormalized Linear Attention}

Let $\F=\R$ or $\C$, and let $X\in\F^{N\times d}$ contain $N$ tokens
with feature dimension $d$. The symbol $\dagger$ denotes transpose
over $\R$ and conjugate transpose over $\C$. For query and key width
$d_k$ and value width $d_v$, define the query, key, and value matrices by
\[
Q=XW_Q,\qquad K=XW_K,\qquad V_{\mathrm{val}}=XW_V,
\]
where $W_Q,W_K\in\F^{d\times d_k}$ and
$W_V\in\F^{d\times d_v}$. With output projection
$W_O\in\F^{d_v\times d}$, the unnormalized dot-product attention
output is
\[
QK^\dagger V_{\mathrm{val}}W_O
=X(W_QW_K^\dagger)(X^\dagger X)(W_VW_O).
\]
Writing $G=X^\dagger X$, $A=W_QW_K^\dagger$, and $B=W_VW_O$, one head is
the vector field
\begin{equation}\label{eq:head}
	F_{A,B}(X)=XAGB.
\end{equation}
We allow arbitrary $A,B\in\Mat$ as generators. The projection
widths give $\operatorname{rank}A\leq d_k$ and
$\operatorname{rank}B\leq d_v$. Taking \(d_k=d_v=d\) allows arbitrary \(A,B\in M_d(\mathbb F)\). Taking \(d_k=d_v=1\) makes both products outer products, yielding rank-one \(A\) and \(B\) when the projection factors are nonzero. A residual block with real step size $h$ applies
$X\mapsto X+hF_{A,B}(X)$, and its parameters may vary between blocks. We also consider, when stated
explicitly, feature-linear fields $F_C(X)=XC$:
\begin{align}
	\mathcal G_{\mathrm{att}}
	&=\{F_{A,B}:A,B\in\Mat\},\label{eq:att-family}\\
	\mathcal G_{\mathrm{lin}}
	&=\{F_C:F_C(X)=XC,\ C\in\Mat\}.\label{eq:lin-family}
\end{align}
Throughout the generation theorem, different attention generators may use different projection matrices. Thus, the Lie algebra is generated by the full family of parameterized heads, rather than by repeatedly composing a single fixed head. Softmax, row normalization, masks, positional terms,
nonidentity kernel features, and feed-forward blocks are outside the
model considered here.

\subsection{Gram-polynomial Coefficients}

Set
\[
V_d=\{G\in M_d(\F):G^\dagger=G\},\qquad W_d=M_d(\F),
\]
and regard both as real vector spaces. Thus, $V_d=\Sym_d(\R)$ or
$\Herm_d(\C)$, respectively. Their real dimensions are
\begin{equation}\label{eq:dimensions-vw}
	(m,q):=(\dim_{\R}V_d,\dim_{\R}W_d)=
	\begin{cases}
		(d(d+1)/2,d^2),&\F=\R,\\
		(d^2,2d^2),&\F=\C.
	\end{cases}
\end{equation}
For $r\geq0$, let $E_r$ be the real vector space of homogeneous
degree-$r$ polynomial maps $P:V_d\to W_d$. Over $\C$, polynomial
means polynomial in the real coordinates of the Hermitian matrix $G$.
Such a coefficient defines the field
\begin{equation}\label{eq:field}
	F_P(X)=XP(X^\dagger X).
\end{equation}
Let $V_d^*$ denote the real dual space of $V_d$ and
$\Sym^r(V_d^*)$ its $r$th symmetric power, identified with the space
of real homogeneous polynomials of degree $r$ on $V_d$. At the
coefficient level,
\begin{equation}\label{eq:er}
	E_r\simeq W_d\otimes_{\R}\Sym^r(V_d^*),\qquad
	\dim_{\R}E_r=q\binom{m+r-1}{r}.
\end{equation}
The integer $r$ is the \emph{Gram degree}: for real $t$,
\begin{equation}\label{eq:homogeneity}
	F_P(tX)=t^{2r+1}F_P(X)\qquad(P\in E_r).
\end{equation}
In particular, $E_0$, $E_1$, and $E_2$ correspond to fields of state
degrees one, three, and five. The degree-zero component consists of feature-linear fields, whereas the attention generators themselves begin at Gram degree one. The head coefficient $G\mapsto AGB$
belongs to $E_1$, whereas $G\mapsto C$ belongs to $E_0$.

We first work with coefficients as polynomials on the entire vector
space $V_d$. This formal viewpoint is independent of the token count
$N$. The distinction from fields evaluated at $G=X^\dagger X$ is
made precise at the end of this section.

\subsection{Bracket and Grading}
We regard $\F^{N\times d}$ as a real state space, including when
$\F=\C$. When \(\mathbb F=\mathbb C\), we identify \(\mathbb C^{N\times d}\) with \(\mathbb R^{2Nd}\) by separating real and imaginary parts. All directional derivatives and Lie brackets are therefore understood in the real sense. The Lie bracket captures the leading order-dependent
interaction between two residual updates and provides the algebraic
operation used in our generation theorem. Consider two attention-head
fields $U=F_{A,B}$ and $V=F_{C,D}$ of the form \eqref{eq:head},
with residual updates
\[
R_U^h(X)=X+hU(X),\qquad R_V^h(X)=X+hV(X).
\]

Applying the $U$-update first and the $V$-update second gives the
exact identity
\[
\begin{aligned}
	R_V^h\circ R_U^h(X)
	&=R_V^h\bigl(X+hU(X)\bigr)\\
	&=X+hU(X)+hV\bigl(X+hU(X)\bigr).
\end{aligned}
\]
For fixed $X$, Taylor expansion of $V$ in the direction $U(X)$ yields
\[
V\bigl(X+hU(X)\bigr)
=
V(X)+hDV(X)[U(X)]+O(h^2).
\]
Here $DV(X)[Z]$ denotes the real directional derivative
\[
DV(X)[Z]
=
\left.\frac{\mathrm{d}}{\mathrm{d}t}
V(X+tZ)\right|_{t=0}.
\]
Substituting the Taylor expansion into the composition gives
\[
\begin{aligned}
	R_V^h\circ R_U^h(X)
	&=X+hU(X)
	+h\Bigl(V(X)+hDV(X)[U(X)]+O(h^2)\Bigr)\\
	&=X+h(U+V)(X)+h^2DV(X)[U(X)]+O(h^3).
\end{aligned}
\]
Reversing the order of the two updates gives
\[
\begin{aligned}
	R_U^h\circ R_V^h(X)
	&=X+h(U+V)(X)+h^2DU(X)[V(X)]+O(h^3).
\end{aligned}
\]

The first-order contributions agree, while the second-order difference depends on the order of the layers. This motivates our bracket convention
\begin{equation}\label{eq:bracket-convention}
[F_P,F_Q]=DF_Q[F_P]-DF_P[F_Q].
\end{equation}
With this convention,
\[
R_V^h\circ R_U^h(X)-R_U^h\circ R_V^h(X)
=h^2[U,V](X)+O(h^3).
\]
The bracket therefore isolates the first nonvanishing term that distinguishes the two update orders. Nested brackets
organize the resulting higher-degree coefficient algebra.
Section~\ref{sec:finite-depth} uses explicit radial Lie expressions
to construct networks that evaluate the associated polynomial maps.

Since $D(X^\dagger X)[Z]=Z^\dagger X+X^\dagger Z$, differentiation of
\eqref{eq:field} gives
\[
DF_P(X)[Z]=ZP(G)+XDP(G)[Z^\dagger X+X^\dagger Z].
\]
Consequently,
\begin{equation}\label{eq:coefficient-bracket}
	[F_P,F_Q](X)=X\mathcal B(P,Q)(G),
\end{equation}
where
\begin{align}
	\mathcal B(P,Q)(G)
	={}&P(G)Q(G)-Q(G)P(G)\notag\\
	&+DQ(G)[P(G)^\dagger G+GP(G)]\notag\\
	&-DP(G)[Q(G)^\dagger G+GQ(G)].\label{eq:bracket-formula}
\end{align}
The derivatives are real Fr\'echet derivatives. Every term of
$\mathcal B(P,Q)$ has Gram degree $r+s$ when $P\in E_r$ and $Q\in E_s$;
hence
\[
\mathcal B(E_r,E_s)\subseteq E_{r+s}.
\]
These derivative terms arise because applying a vector field changes not only the outer factor \(X\), but also the Gram matrix \(G=X^\dagger X\) on which the coefficient depends. In particular, the bracket of two
attention heads lies in $E_2$ and is generally not just the matrix
commutator of their coefficients.

For a subset $\mathcal S\subseteq\bigoplus_{r\geq0}E_r$, let
$\operatorname{Lie}_{\mathbb R}(\mathcal S)$ denote the smallest
real vector subspace containing $\mathcal S$ and closed under
the coefficient bracket $\mathcal B$ in~\eqref{eq:bracket-formula}. Equivalently, it
consists of all finite real linear combinations of elements
of $\mathcal S$ and their iterated brackets. We define
\[
\mathfrak L^{\mathrm{att}}
=
\operatorname{Lie}_{\mathbb R}
\{G\mapsto AGB:A,B\in\Mat\},
\qquad
\mathfrak L_r^{\mathrm{att}}
=
\mathfrak L^{\mathrm{att}}\cap E_r.
\]
Different occurrences of the generators may use different
matrices $A$ and $B$. The subscript $r$ selects the homogeneous
component of Gram degree $r$. The coefficient bracket in (\ref{eq:bracket-formula}) is induced by the vector-field Lie bracket through the representation (\ref{eq:coefficient-bracket}). It therefore satisfies the Lie-algebra identities on the formal coefficient space. Moreover, when \(N\geq d\), evaluation at \(G=X^\dagger X\) is injective, so distinct formal coefficients correspond to distinct realized vector fields. Our structural question is to determine
$\mathfrak L_r^{\mathrm{att}}$ for every $r$.

\subsection{Token Equivariance and Gram Representation}

We now justify the Gram form used above. Let $F:\F^{N\times d}\to
\F^{N\times d}$ be an interaction field, and impose the left
equivariance condition from \eqref{eq:intro-equivariance}:
\begin{equation}\label{eq:token-equivariance}
	F(UX)=UF(X)\qquad
	(U\in O(N)\text{ over }\R\text{ or }U\in U(N)\text{ over }\C).
\end{equation}
This is a modeling assumption about token-space symmetry. It is
stronger than equivariance under permutations of token positions.

\begin{proposition}[Gram representation]
	\label{prop:gram-representation}
	If $F$ satisfies \eqref{eq:token-equivariance}, a matrix-valued
	function $H$ exists on the attainable Gram set
	\[
	\mathcal C_{N,d}
	=\{G\in V_d:G\succeq0,\ \operatorname{rank}G\leq N\}
	\]
	such that
	\begin{equation}\label{eq:equivariant-representation}
		F(X)=XH(X^\dagger X).
	\end{equation}
	For positive-definite $G$ (possible when $N\geq d$), $H(G)$ is uniquely
	determined by $F$.
\end{proposition}

\begin{proof}
	Fix $X$ and let $S=\operatorname{im}X\subseteq\F^N$.
	Using the orthogonal decomposition $\F^N=S\oplus S^\perp$,
	define the linear transformation $U_0$ by
	\[
	U_0(s+t)=s-t,
	\qquad s\in S,\quad t\in S^\perp.
	\]
	Thus, $U_0$ acts as the identity on $S$ and as minus the
	identity on $S^\perp$. It is orthogonal over $\R$ and unitary
	over $\C$. Since every column of $X$ belongs to $S$, we have
	$U_0X=X$. Equivariance therefore gives
	\[
	F(X)=F(U_0X)=U_0F(X).
	\]
	
	Write the $j$th column of $F(X)$ as
	\[
	f_j=s_j+t_j,
	\qquad s_j\in S,\quad t_j\in S^\perp.
	\]
	The identity $F(X)=U_0F(X)$ implies
	\[
	s_j+t_j=f_j=U_0f_j=s_j-t_j,
	\]
	hence $t_j=0$. Consequently, every column of $F(X)$ lies
	in $S=\operatorname{im}X$.
	
	Writing $X=[x_1,\ldots,x_d]$, we may therefore choose
	coefficients $h_{ij}\in\F$ such that
	\[
	f_j=\sum_{i=1}^d h_{ij}x_i,
	\qquad j=1,\ldots,d.
	\]
	Let $H_X=(h_{ij})_{i,j=1}^d$. By columnwise matrix
	multiplication, these identities give
	\[
	F(X)=[f_1,\ldots,f_d]=XH_X.
	\] Choose the canonical matrix
	$H_X=X^+F(X)$, where $X^+$ is the Moore--Penrose pseudoinverse. Since every column of \(F(X)\) lies in the column space of \(X\), this choice satisfies \(XH_X=F(X)\), even when \(X\) is rank deficient.
	
	If $Y^\dagger Y=X^\dagger X$, the map $Xv\mapsto Yv$ is a well-defined
	isometry from $\operatorname{im}X$ onto $\operatorname{im}Y$. Extend it
	to an orthogonal or unitary matrix $U$ on $\F^N$; then $Y=UX$.
	Equivariance and $(UX)^+=X^+U^\dagger$ give
	\[
	H_Y=Y^+F(Y)=X^+U^\dagger UF(X)=H_X.
	\]
	Therefore $H_X$ depends only on $G=X^\dagger X$, defining $H(G)$ on
	$\mathcal C_{N,d}$ and proving \eqref{eq:equivariant-representation}.
	If $G$ is positive definite, $X$ has full column rank and
	$H(G)=G^{-1}X^\dagger F(X)$ is the unique possible coefficient.
\end{proof}

Every attention head satisfies \eqref{eq:token-equivariance}, since
$(UX)^\dagger(UX)=X^\dagger X$. Conversely, the proposition gives a
representation on attainable Gram matrices but, by itself, imposes no
polynomial or Taylor regularity on $H$. For the local Taylor
motivation, assume in addition that $H$ is the restriction of a
$C^{R+1}$ map on a neighborhood of $0$ in $V_d$ and that $H(0)=0$.
Writing $T_R$ for its Taylor polynomial through degree $R$ gives
\begin{equation}\label{eq:gram-taylor}
	F(X)=XT_R(X^\dagger X)+O(\|X\|^{2R+3})\qquad(X\to0).
\end{equation}
The Taylor expansion above motivates the study of finite-degree Gram-polynomial targets in the sequel. The generation theorem concerns these polynomial
coefficients; it does not assert that every equivariant field is itself
polynomial.

Finally, a formal polynomial coefficient need not be uniquely
determined by its realized field for every $N$. If $N\geq d$ and
$XP(X^\dagger X)=0$ for all $X$, then full-column-rank $X$ shows that
$P$ vanishes on the open positive-definite cone, hence identically on
$V_d$. When $N<d$, all attainable Gram matrices have rank at most
$N$; for example, the nonzero formal coefficient $P(G)=\det(G)I_d$
induces the identically zero vector field on the attainable input space. We state the structure theorem at the formal
coefficient level, so its identities can be evaluated for every token
count without confusing these two notions of equality.

\section{Exact Graded Structure of Unnormalized Attention}
\label{sec:structure}

We first determine the coefficient algebra generated by the full
parameterized family of attention heads. All spans, Lie brackets,
and dimensions below are over $\R$, including when $\F=\C$.
The Gram grading separates the question into homogeneous degrees:
degree-one heads are the generators, and each bracket adds the
degrees of its inputs.

The structural theorem identifies every generated component and
provides the algebraic input for the exact representation in
Section~\ref{sec:finite-depth}. Its proof in Section~\ref{sec:proof}
uses a specific family of nested radial brackets. Those expressions
will subsequently be evaluated in parallel feature blocks to obtain
explicit layer, width, and head-count bounds.

\begin{theorem}[Complete positive-degree generation]
	\label{thm:structure}
	Let $d\geq2$ and $\F=\R$ or $\C$. The formal Lie algebra generated by
	the unnormalized attention fields \eqref{eq:att-family} satisfies
	\begin{equation}\label{eq:structure-degrees}
		\mathfrak L^{\mathrm{att}}_0=\{0\},\qquad
		\mathfrak L^{\mathrm{att}}_r=E_r\quad(r\geq1).
	\end{equation}
	For $N\geq d$, these are also the spaces of distinct realized vector
	fields on $\F^{N\times d}$.
\end{theorem}

Thus, every homogeneous Gram-polynomial coefficient of positive degree can be expressed as a finite real linear combination of iterated Lie brackets of attention-head coefficients. In particular, heads span
$E_1$, their brackets span $E_2$, and iterated brackets supply every
higher degree. The assertion concerns the full parameterized family,
with parameters allowed to differ among generators. When $N<d$,
evaluation of formal coefficients may identify distinct elements,
as explained in Section~\ref{sec:model}; the formal identities still
give identities of realized fields for every $N$.

\begin{corollary}[Rank-one heads suffice]\label{cor:rankone}
	For $d\geq2$, restricting both flanking matrices $A$ and $B$ to rank
	one leaves the formal attention-generated Lie algebra unchanged.
\end{corollary}

The rank-one restriction applies separately to each generator in the Lie expression; different generators may use different pairs of rank-one matrices. Indeed, take rank
decompositions
\[
A=\sum_{i=1}^{k_A}u_i v_i^\dagger,
\qquad
B=\sum_{j=1}^{k_B}s_j t_j^\dagger.
\]
Then
\[
AGB
=
\sum_{i=1}^{k_A}\sum_{j=1}^{k_B}
(u_i v_i^\dagger)\,G\,(s_j t_j^\dagger).
\]
Thus, every unrestricted head is a finite sum of heads whose
two flanking matrices have rank one. Conversely, every rank-one head belongs to the unrestricted generator family. Therefore, the two generator families have the same real linear span and generate identical Lie algebras.

For a graded real vector space
$\mathfrak L=\bigoplus_{r\geq0}\mathfrak L_r$
with finite-dimensional homogeneous components, its Hilbert
series is the formal power series
\[
H_{\mathfrak L}(z)
=
\sum_{r\geq0}\dim_{\R}\mathfrak L_r\,z^r.
\]
Thus, the coefficient of $z^r$ records the real dimension
of the component of Gram degree $r$.

\begin{corollary}[Dimensions and Hilbert series]\label{cor:dimensions}
	Let $d\geq 2$, $m,q$ be as in \eqref{eq:dimensions-vw}. For attention alone,
	\begin{equation}\label{eq:structure-dimensions}
		\dim_{\R}\mathfrak L^{\mathrm{att}}_r
		=q\binom{m+r-1}{r}\quad(r\geq1),\qquad
		H_{\mathrm{att}}(z)
		=q\bigl((1-z)^{-m}-1\bigr).
	\end{equation}
	If all feature-linear fields are also allowed, the Hilbert series is
	$H_{\mathrm{all}}(z)=q(1-z)^{-m}$. Here $z$ records Gram degree.
\end{corollary}

Indeed, \eqref{eq:er} counts the coefficient monomials in $E_r$, and
the theorem says that every one of them occurs. For reference,
Table~\ref{tab:dimensions} gives the first three positive degrees.
In the complex case, the dimensions are computed using the \(d^2\) independent real coordinates of the Hermitian Gram matrix and the \(2d^2\)-dimensional real output space. Consequently, they cannot be obtained by simply doubling the corresponding real-case dimensions.
\begin{table}[t]

	\centering
	\begin{tabular}{ccrrrr}
		\toprule
		$\F$ & $d$ & $m$ & $\dim E_1$ & $\dim E_2$ & $\dim E_3$\\
		\midrule
		$\R$ & 2 & 3 & 12 & 24 & 40\\
		$\C$ & 2 & 4 & 32 & 80 & 160\\
		$\R$ & 3 & 6 & 54 & 189 & 504\\
		$\C$ & 3 & 9 & 162 & 810 & 2970\\
		\bottomrule
	\end{tabular}
    \caption{Real dimensions of formal coefficient spaces in low positive
	Gram degrees. Here $m=\dim_{\R}V_d$ is the number of independent
	real coordinates of the symmetric ($\F=\R$) or Hermitian
	($\F=\C$) matrix variable $G$.}
	\label{tab:dimensions}
\end{table}

\begin{corollary}[Adding unrestricted linear fields]
	\label{cor:linear}
	Let $d\geq 2$. If all fields $X\mapsto XC$, $C\in\Mat$, are added to the attention
	generators, the generated formal algebra is
	$E_0\ltimes\bigoplus_{r\geq1}E_r$ and has degree-$r$ component $E_r$
	for every $r\geq0$.
\end{corollary}
The semidirect-product structure reflects the fact that feature-linear fields form a Lie algebra and act on the positive-degree coefficient algebra through the coefficient bracket, while the latter is closed under brackets and forms an ideal.

Assume $d\geq2$, and write
\[
\mathfrak I=\bigoplus_{r\geq1}E_r
\]
for the positive-degree part of the formal coefficient algebra.
To verify that $\mathfrak I$ is an ideal, first take a constant
coefficient $C\in E_0$ and a homogeneous coefficient $Q\in E_r$,
where $r\geq1$. Since $DC=0$, the coefficient bracket reduces to
\[
\mathcal B(C,Q)(G)
=
CQ(G)-Q(G)C
+
DQ(G)[C^\dagger G+GC].
\]
The first two terms have Gram degree $r$. The derivative $DQ$
has degree $r-1$, while its argument is linear in $G$, so the
last term also has degree $r$. Hence
$\mathcal B(E_0,E_r)\subseteq E_r$. Together with
$\mathcal B(E_r,E_s)\subseteq E_{r+s}$ for $r,s\geq1$,
this gives
\[
\mathcal B(E_0\oplus\mathfrak I,\mathfrak I)
\subseteq\mathfrak I.
\]
Thus, taking a bracket with a positive-degree coefficient
cannot produce a nonzero constant term. Consequently, the attention-generated Lie algebra cannot contain degree-zero coefficients, even though adding feature-linear generators supplies the missing degree-zero component.

To relate this structure to the class of target coefficients,
decompose any polynomial $P$ into its homogeneous parts:
\[
P(G)=C+\sum_{r=1}^{R}P_r(G),
\qquad
C=P(0),\quad P_r\in E_r.
\]
By the generation theorem,
$\mathfrak L^{\mathrm{att}}=\mathfrak I$. Consequently,
\[
P\in\mathfrak L^{\mathrm{att}}
\quad\Longleftrightarrow\quad
C=0
\quad\Longleftrightarrow\quad
P(0)=0.
\]
The attention generators therefore generate precisely the
polynomial coefficients with vanishing constant term.
Adding all feature-linear fields $X\mapsto XC$ supplies the
missing space $E_0$ and allows arbitrary polynomial coefficients.
Although $C$ is constant as a function of $G$, its associated
vector field $X\mapsto XC$ is linear in the state variable $X$.

Within the space of formal Gram-polynomial coefficients, membership in the attention-generated Lie algebra is characterized exactly by the vanishing of the constant coefficient \(P(0)\). In the exact representation of
Section~\ref{sec:finite-depth}, the unchanged input block and a
linear output map also realize $XP(0)$. The network representation
therefore covers every Gram polynomial, while the Lie decomposition
is needed only for its positive-degree part. This use of the output
map leaves the generating family in
Theorem~\ref{thm:structure} unchanged.

The feature-dimension condition in Theorem~\ref{thm:structure} is
essential.
\begin{proposition}[The one-dimensional exception]\label{prop:d1}
	If $d=1$ and $\F=\R$, attention alone has
	$\mathfrak L_1^{\mathrm{att}}=E_1$ and
	$\mathfrak L_r^{\mathrm{att}}=0$ for $r\geq2$. If $d=1$ and
	$\F=\C$, then $\mathfrak L_1^{\mathrm{att}}=E_1$ and
	$
\mathfrak L_r^{\mathrm{att}}
=
\{\mathrm{i}cg^r:c\in\mathbb R\}$
for $r\geq2$, where
	$g=X^\dagger X$ is the scalar Gram variable.
\end{proposition}

For $d\geq2$, the remaining task is constructive: we need finite
expressions for the generated coefficients before assigning network
resources to them. The next section proves degree-one spanning and
radial bracket surjectivity, which together yield the radial Lie
decompositions used in Section~\ref{sec:finite-depth}.

\section{Proofs of the Structural Results}\label{sec:proof}

The proof of the complete generation theorem follows a graded
induction on the Gram degree and has three steps. First, we show
that rank-one attention heads span the entire degree-one
coefficient space $E_1$. This makes available, in particular,
the radial coefficients
\[
    R_\ell(G)=\ell(G)I_d,
    \qquad \ell\in V_d^*.
\]
Second, we prove that taking Lie brackets with these radial
coefficients generates every higher-degree component:
\[
    \operatorname{span}_{\R}
    \bigl\{
    \mathcal B(R_\ell,Q):
    \ell\in V_d^*,\ Q\in E_r
    \bigr\}
    =E_{r+1},
    \qquad r\geq1.
\]
This surjectivity result provides the induction step. Finally,
we combine the degree-one spanning result and radial bracket
surjectivity to prove Theorem~\ref{thm:structure}.

The main difficulty lies in the second step. Although the
radial bracket formula is explicit, its second term contains
a correction induced by the variation of the Gram matrix.
We handle this term using finite-dimensional duality and the
action of trace-zero matrices on the space of Gram-linear
functionals.

\subsection{Degree-one Spanning}

\begin{lemma}\label{lem:degree-one}
	For $\F=\R$ or $\C$,
	\[
	\Span\{G\mapsto AGB:A,B\in W_d,\
	\operatorname{rank}A=\operatorname{rank}B=1\}=E_1.
	\]
\end{lemma}

\begin{proof}
	All linear spans in this proof are taken over $\R$.
	Let $E_{ij}$ denote the matrix unit whose $(i,j)$ entry is $1$
	and whose other entries are zero. Direct multiplication gives
	\begin{equation}\label{eq:matrix-unit}
		E_{ik}GE_{\ell j}=G_{k\ell}E_{ij}.
	\end{equation}
	By choosing the two flanking matrices as matrix units,
	the resulting coefficient map extracts the $(k,\ell)$ entry
	of $G$ and places this scalar in the $(i,j)$ entry of the
	output matrix. Both flanking matrices have rank one.
	
	We first consider the real case.
	A matrix $G\in\Sym_d(\R)$ is uniquely determined by its entries
	$G_{k\ell}$ with $k\leq\ell$; these entries form a system of
	real linear coordinates on $\Sym_d(\R)$.
	Let
	\[
	L:\Sym_d(\R)\longrightarrow M_d(\R)
	\]
	be any real-linear map.
	For each output position $(i,j)$, the scalar-valued map
	$G\mapsto [L(G)]_{ij}$ is a real linear form in these coordinates.
	Consequently, there are real constants $c_{ij,k\ell}$ such that
	\[
	[L(G)]_{ij}
	=
	\sum_{1\leq k\leq\ell\leq d}
	c_{ij,k\ell}G_{k\ell}.
	\]
	Expanding the output matrix in the basis $\{E_{ij}\}$ yields
	\[
	L(G)
	=
	\sum_{i,j=1}^{d}
	\sum_{1\leq k\leq\ell\leq d}
	c_{ij,k\ell}G_{k\ell}E_{ij}.
	\]
	Each summand is supplied by \eqref{eq:matrix-unit}.
	Hence the rank-one coefficient maps span all real-linear maps
	from $\Sym_d(\R)$ to $M_d(\R)$.
	
	We next consider the complex case.
	Here $G$ is Hermitian, so $G_{\ell k}=\overline{G_{k\ell}}$.
	Its independent real coordinates are
	\[
	G_{kk}\quad (1\leq k\leq d),
	\qquad
	\operatorname{Re}G_{k\ell},\ 
	\operatorname{Im}G_{k\ell}
	\quad (1\leq k<\ell\leq d).
	\]
	The output space $W_d$, regarded as a real vector space,
	has basis
	\[
	\{E_{ij},\,\mathrm{i}E_{ij}:1\leq i,j\leq d\}.
	\]
	Because the coefficient spaces are regarded as real vector
	spaces, it suffices to construct every pairing between an
	independent real coordinate of the Hermitian input and an
	element of the real output basis using real linear
	combinations of rank-one head coefficients.
	
	For the diagonal coordinates, \eqref{eq:matrix-unit} gives
	\[
	G_{kk}E_{ij}=E_{ik}GE_{kj},
	\qquad
	G_{kk}(\mathrm{i}E_{ij})
	=(\mathrm{i}E_{ik})GE_{kj}.
	\]
	For $k<\ell$, the Hermitian symmetry of $G$ gives
	\[
	\operatorname{Re}G_{k\ell}
	=\frac{G_{k\ell}+G_{\ell k}}{2},
	\qquad
	\operatorname{Im}G_{k\ell}
	=\frac{G_{k\ell}-G_{\ell k}}{2\mathrm{i}}.
	\]
	Since a Hermitian matrix satisfies
	$G_{\ell k}=\overline{G_{k\ell}}$, the two ordered entries
	jointly recover the real and imaginary parts of each
	off-diagonal coordinate. Using both ordered entries in
	\eqref{eq:matrix-unit}, we obtain
	\begin{align*}
		(\operatorname{Re}G_{k\ell})E_{ij}
		&=
		\frac12\bigl(
		E_{ik}GE_{\ell j}
		+E_{i\ell}GE_{kj}
		\bigr),\\
		(\operatorname{Im}G_{k\ell})E_{ij}
		&=
		\frac12\bigl(
		(-\mathrm{i}E_{ik})GE_{\ell j}
		+(\mathrm{i}E_{i\ell})GE_{kj}
		\bigr),\\
		(\operatorname{Re}G_{k\ell})(\mathrm{i}E_{ij})
		&=
		\frac12\bigl(
		(\mathrm{i}E_{ik})GE_{\ell j}
		+(\mathrm{i}E_{i\ell})GE_{kj}
		\bigr),\\
		(\operatorname{Im}G_{k\ell})(\mathrm{i}E_{ij})
		&=
		\frac12\bigl(
		E_{ik}GE_{\ell j}
		-E_{i\ell}GE_{kj}
		\bigr).
	\end{align*}
	Every flanking matrix displayed above has rank one, and every
	linear-combination coefficient outside the matrix products
	is real. Thus, all pairings of the independent real input
	coordinates with the real output basis are available.
	
	As in the real case, every real-linear map is a real linear
	combination of these coordinate maps. Conversely, each map
	$G\mapsto BGC$ is real-linear in $G$ and hence belongs to $E_1$.
	Therefore the rank-one coefficient maps span exactly $E_1$
	in both cases.
\end{proof}

%

In particular, for every $\ell\in V_d^*$ the radial coefficient
\begin{equation}\label{eq:radial}
	R_\ell(G)=\ell(G)I_d
\end{equation}
lies in the rank-one head span, since
\begin{equation}\label{eq:radial-coordinate-sum}
	R_\ell(G)=\sum_{j=1}^{d}\ell(G)E_{jj}.
\end{equation}

\subsection{Radial Brackets}
We first examine how an infinitesimal right-linear
transformation of the feature coordinates acts on a scalar
Gram functional.
Fix $C\in W_d$ and consider the infinitesimal transformation
\[
X_\varepsilon=X(I_d+\varepsilon C),
\qquad \varepsilon\in\R.
\]
Writing $G=X^\dagger X$, the corresponding Gram matrix satisfies
\begin{align*}
	G_\varepsilon
	&=X_\varepsilon^\dagger X_\varepsilon\\
	&=(I_d+\varepsilon C)^\dagger
	G(I_d+\varepsilon C)\\
	&=G+\varepsilon(C^\dagger G+GC)
	+\varepsilon^2 C^\dagger GC.
\end{align*}
Thus, the infinitesimal change of $G$ induced by the feature
transformation is
\[
\left.\frac{d}{d\varepsilon}G_\varepsilon
\right|_{\varepsilon=0}
=C^\dagger G+GC.
\]

Now let $\ell\in V_d^*$ be a real-linear coordinate function
on the Gram space. By linearity,
\[
\ell(G_\varepsilon)
=
\ell(G)
+\varepsilon\,\ell(C^\dagger G+GC)
+O(\varepsilon^2).
\]
The coefficient of $\varepsilon$ records the first-order
variation of $\ell(G)$ under this feature transformation.
We therefore define $\rho_C$ as the induced infinitesimal
action of the feature transformation on linear functionals
of the Gram matrix:
\begin{equation}\label{eq:rho}
	(\rho_C\ell)(G)=
	\left.\frac{d}{d\varepsilon}
	\ell\!\left(
	(I_d+\varepsilon C)^\dagger
	G(I_d+\varepsilon C)
	\right)\right|_{\varepsilon=0} =\ell(C^\dagger G+GC).
\end{equation}

\begin{lemma}[Radial bracket formula]\label{lem:radial-formula}
	If $g:V_d\to\R$ is homogeneous of degree $r\geq1$ and $C\in W_d$,
	then
	\begin{equation}\label{eq:radial-formula}
		\mathcal B(R_\ell,gC)
		=2r\,\ell g\,C-g(\rho_C\ell)I_d.
	\end{equation}
\end{lemma}

\begin{proof}
	Since $R_\ell(G)=\ell(G)I_d$, the matrix-valued functions
	$R_\ell(G)$ and $g(G)C$ commute pointwise: the former is a
	scalar multiple of the identity matrix. Moreover, for every $Z\in V_d$,
	\[
	DR_\ell(G)[Z]=\ell(Z)I_d,
	\qquad
	D(gC)(G)[Z]=Dg(G)[Z]\,C.
	\]
	
	Because $\ell(G)$ is real,
	\[
	R_\ell(G)^\dagger G+GR_\ell(G)
	=
	2\ell(G)G.
	\]
	The derivative term involving $gC$ is therefore
	\[
	\begin{aligned}
		D(gC)(G)
		[R_\ell(G)^\dagger G+GR_\ell(G)]
		&=Dg(G)[2\ell(G)G]\,C\\
		&=2\ell(G)Dg(G)[G]\,C\\
		&=2r\ell(G)g(G)C.
	\end{aligned}
	\]
	In the last step, we used Euler's identity
	$Dg(G)[G]=rg(G)$, obtained by differentiating
	$g((1+t)G)=(1+t)^r g(G)$ at $t=0$.
	
	For the other derivative term, the fact that $g(G)$ is
	real gives
	\[
	(g(G)C)^\dagger G+G(g(G)C)
	=
	g(G)(C^\dagger G+GC).
	\]
	Hence, by the real linearity of $\ell$,
	\[
	\begin{aligned}
		DR_\ell(G)
		[(g(G)C)^\dagger G+G(g(G)C)]
		&=g(G)\ell(C^\dagger G+GC)I_d\\
		&=g(G)(\rho_C\ell)(G)I_d.
	\end{aligned}
	\]
	Substituting these expressions into
	\eqref{eq:bracket-formula}, with the latter term subtracted,
	yields
	\[
	\mathcal B(R_\ell,gC)(G)
	=
	2r\ell(G)g(G)C
	-
	g(G)(\rho_C\ell)(G)I_d,
	\]
	as claimed.
\end{proof}

The second term in \eqref{eq:radial-formula} accounts for
	the variation of the Gram-dependent coefficient $R_\ell$
	induced by the vector field $F_{gC}$. In particular, when
	$C=I_d$,
$\rho_{I_d}\ell=2\ell$, and hence
\begin{equation}\label{eq:radial-self-bracket}
	\mathcal B(R_\ell,gI_d)=2(r-1)\ell g\,I_d.
\end{equation}
Thus, two degree-one radial fields of the form $R_\ell$
	commute. Generating higher-degree coefficients therefore
	requires introducing nonradial degree-one coefficients.

For a concrete real two-feature calculation, write
\[
G=\begin{pmatrix}a&b\\b&c\end{pmatrix},\qquad
R_a(G)=aI_2,\qquad Q(G)=aE_{22}.
\]
Both inputs are in the rank-one head span:
$aI_2=E_{11}GE_{11}+E_{21}GE_{12}$ and
$aE_{22}=E_{21}GE_{12}$. Since $\rho_{E_{22}}a=0$,
\begin{equation}\label{eq:d2-example}
	\mathcal B(R_a,aE_{22})=2a^2E_{22}.
\end{equation}
The next lemma shows that this degree-raising mechanism spans
every higher-degree direction, not just this example.

\subsection{Surjectivity in Every Higher Degree}

\begin{lemma}[Radial bracket surjectivity]\label{lem:surjective}
    If $d\geq2$, then for every $r\geq1$,
    \begin{equation}\label{eq:surjectivity}
        \Span\{\mathcal B(R_\ell,Q):
        \ell\in V_d^*,\ Q\in E_r\}=E_{r+1}.
    \end{equation}
\end{lemma}

\begin{proof}
    We argue by finite-dimensional duality. Set
    \[
    \mathcal S_{r+1}
    :=
    \Span\{\mathcal B(R_\ell,Q):
    \ell\in V_d^*,\ Q\in E_r\}.
    \]
    The grading gives $\mathcal S_{r+1}\subseteq E_{r+1}$.
    Since $E_{r+1}$ is finite-dimensional, it suffices to show
    that every real linear functional
    $T\in E_{r+1}^*$ satisfying
    $T|_{\mathcal S_{r+1}}=0$ is zero. Fix such a functional $T$.

    The proof proceeds in three steps. First, the annihilation
    condition determines $T$ through a symmetric multilinear
    form $t$ and yields a transfer identity for the operators
    $\rho_C$. Second, the commutator relations force $t$ to
    vanish whenever one argument lies in the image of an
    operator induced by a trace-zero matrix. Finally, we show
    that these images span $V_d^*$, which gives $t=0$ and hence
    $T=0$.

    \smallskip
    \noindent\textit{Step 1. From radial brackets to a transfer identity.}

    Define
    \[
    t(\ell_0,\ldots,\ell_r)
    :=
    T((\ell_0\cdots\ell_r)I_d).
    \]
    Since multiplication of scalar linear forms is multilinear
    and commutative, $t$ is a symmetric real $(r+1)$-linear
    form on $V_d^*$. Although $t$ is defined using only
    coefficients proportional to $I_d$, the annihilation
    condition will relate it to $T$ on arbitrary
    matrix-valued coefficients.

    Take $g=\ell_1\cdots\ell_r$ in
    \eqref{eq:radial-formula}. Since $gC\in E_r$ and
    $T$ vanishes on $\mathcal S_{r+1}$, we have
    \[
    \begin{aligned}
        0
        &=T\bigl(\mathcal B(R_{\ell_0},gC)\bigr)\\
        &=2r\,T((\ell_0\ell_1\cdots\ell_r)C)
        -T\bigl(((\rho_C\ell_0)\ell_1\cdots\ell_r)I_d\bigr).
    \end{aligned}
    \]
    Thus, for every $C\in W_d$,
    \begin{equation}\label{eq:annihilator-relation}
        2r\,T((\ell_0\cdots\ell_r)C)
        =
        t(\rho_C\ell_0,\ell_1,\ldots,\ell_r).
    \end{equation}
    This identity will also allow us to recover $T=0$ once
    we have proved $t=0$.

    Exchanging $\ell_0=u$ and $\ell_1=v$ leaves the
    scalar product $uv\ell_2\cdots\ell_r$ unchanged.
    Comparing the resulting instances of
    \eqref{eq:annihilator-relation} and using the symmetry
    of $t$, we obtain
    \begin{equation}\label{eq:rho-selfadj}
    \begin{aligned}
        t(\rho_Cu,v,\ell_2,\ldots,\ell_r)
        &=2r\,T\bigl((uv\ell_2\cdots\ell_r)C\bigr)\\
        &=t(\rho_Cv,u,\ell_2,\ldots,\ell_r)\\
        &=t(u,\rho_Cv,\ell_2,\ldots,\ell_r).
    \end{aligned}
    \end{equation}
    Hence $\rho_C$ can be transferred between the first two
    arguments of $t$. By symmetry, the same holds for any
    pair of arguments. When $r=1$, the list
    $\ell_2,\ldots,\ell_r$ is absent.

    \smallskip
    \noindent\textit{Step 2. Commutators and trace-zero directions.}

    We first compute the commutators of the induced operators.
    Put
    \[
    L_C(G):=C^\dagger G+GC,
    \qquad
    [C,D]:=CD-DC.
    \]
    By definition, $\rho_C\ell=\ell\circ L_C$.
    Expanding the two compositions gives
    \[
    \begin{aligned}
        L_D L_C(G)
        &=D^\dagger C^\dagger G+D^\dagger GC
        +C^\dagger GD+GCD,\\
        L_C L_D(G)
        &=C^\dagger D^\dagger G+C^\dagger GD
        +D^\dagger GC+GDC.
    \end{aligned}
    \]
    Subtracting and cancelling the mixed terms yields
    \[
    \begin{aligned}
        (L_D L_C-L_C L_D)(G)
        &=(D^\dagger C^\dagger-C^\dagger D^\dagger)G
        +G(CD-DC)\\
        &=[C,D]^\dagger G+G[C,D]\\
        &=L_{[C,D]}(G).
    \end{aligned}
    \]
    Moreover,
    \[
    \rho_C\rho_D\ell
    =(\ell\circ L_D)\circ L_C
    =\ell\circ L_D\circ L_C.
    \]
    Consequently,
    \[
    \begin{aligned}
        [\rho_C,\rho_D]\ell
        &=\ell\circ(L_D L_C-L_C L_D)\\
        &=\ell\circ L_{[C,D]}
        =\rho_{[C,D]}\ell,
    \end{aligned}
    \]
    so
    \begin{equation}\label{eq:rho-commutator}
        [\rho_C,\rho_D]=\rho_{[C,D]}.
    \end{equation}

    We now combine this commutator identity with the transfer
    identity from Step~1. The key observation is that the
    same commutator can be transferred between two arguments
    with either sign, forcing the resulting pairing to vanish.

    Fix the remaining arguments $\ell_2,\ldots,\ell_r$,
    if any, and write
    \[
    \beta(u,v):=t(u,v,\ell_2,\ldots,\ell_r).
    \]
    This is a symmetric real bilinear form, and
    \eqref{eq:rho-selfadj} gives
    \[
    \beta(\rho_Cu,v)=\beta(u,\rho_Cv)
    \qquad(C\in W_d).
    \]
    No nondegeneracy of $\beta$ is needed. Applying this
    transfer identity twice, we obtain
    \[
    \begin{aligned}
        \beta([\rho_C,\rho_D]u,v)
        &=\beta(\rho_C\rho_Du,v)
        -\beta(\rho_D\rho_Cu,v)\\
        &=\beta(\rho_Du,\rho_Cv)
        -\beta(\rho_Cu,\rho_Dv)\\
        &=\beta(u,\rho_D\rho_Cv)
        -\beta(u,\rho_C\rho_Dv)\\
        &=-\beta(u,[\rho_C,\rho_D]v).
    \end{aligned}
    \]
    On the other hand, \eqref{eq:rho-commutator} and
    \eqref{eq:rho-selfadj}, applied with the matrix $[C,D]$,
    give
    \[
    \begin{aligned}
        \beta([\rho_C,\rho_D]u,v)
        &=\beta(\rho_{[C,D]}u,v)\\
        &=\beta(u,\rho_{[C,D]}v)\\
        &=\beta(u,[\rho_C,\rho_D]v).
    \end{aligned}
    \]
    These two identities imply that
    $\beta(\rho_{[C,D]}u,v)=0$. Since the remaining
    arguments were arbitrary, we conclude that
    \begin{equation}\label{eq:t-commutator-zero}
        t(\rho_{[C,D]}u,v,\ell_2,\ldots,\ell_r)=0.
    \end{equation}

    To extend this vanishing relation from commutators to all
    trace-zero matrices, define
    \[
    \mathfrak{sl}_d(\F)
    :=
    \{K\in W_d:\operatorname{tr}K=0\},
    \]
    regarded as a real vector space. We verify that it is
    precisely the real span of matrix commutators. First,
    \[
    \operatorname{tr}[C,D]
    =\operatorname{tr}(CD)-\operatorname{tr}(DC)=0.
    \]
    Conversely, if $K=(k_{ij})$ has zero trace, then
    \[
    K
    =
    \sum_{i\ne j}k_{ij}E_{ij}
    +
    \sum_{i=1}^{d-1}k_{ii}(E_{ii}-E_{dd}),
    \]
    because $k_{dd}=-\sum_{i=1}^{d-1}k_{ii}$.
    The required basis matrices are commutators:
    \[
    E_{ij}=[E_{ii},E_{ij}]
    \quad(i\ne j),
    \qquad
    E_{ii}-E_{dd}=[E_{id},E_{di}]
    \quad(i<d).
    \]
    When $\F=\C$, their imaginary multiples are also
    commutators, since
    \[
    iE_{ij}=[iE_{ii},E_{ij}],
    \qquad
    i(E_{ii}-E_{dd})=[iE_{id},E_{di}].
    \]
    Separating real and imaginary parts proves the claim over
    $\C$ as well as over $\R$. Since $K\mapsto\rho_K$ is
    real linear, \eqref{eq:t-commutator-zero} therefore gives
    \[
    t(\rho_Ku,v,\ell_2,\ldots,\ell_r)=0
    \qquad(K\in\mathfrak{sl}_d(\F)).
    \]

    \smallskip
    \noindent\textit{Step 3. Spanning the dual Gram-coordinate space.}

    Step~2 shows that $t$ vanishes whenever its first argument
    lies in the span of the vectors $\rho_Ku$ with
    $\operatorname{tr}K=0$. It remains to show that these
    directions span all of $V_d^*$. More precisely, with
    both $K$ and $u$ allowed to vary, we prove
    \begin{equation}\label{eq:rho-span}
        \Span\{\rho_Ku:
        K\in\mathfrak{sl}_d(\F),\ u\in V_d^*\}
        =V_d^*.
    \end{equation}
    Let $\mathcal W$ denote the span on the left. We again
    use finite-dimensional duality, this time on $V_d^*$:
    it suffices to show that the annihilator of $\mathcal W$
    is trivial. Under the natural identification
    $(V_d^*)^*\simeq V_d$, an element of this annihilator
    is a matrix $G\in V_d$ satisfying
    \[
    0=(\rho_Ku)(G)
    =u(K^\dagger G+GK)
    \]
    for every $u\in V_d^*$ and every
    $K\in\mathfrak{sl}_d(\F)$. Since linear functionals
    separate points of $V_d$, this is equivalent to
    \[
    K^\dagger G+GK=0
    \qquad(K\in\mathfrak{sl}_d(\F)).
    \]

    This condition is invariant under orthogonal or unitary
    changes of basis. Indeed, if
    $G'=U^\dagger GU$ and $K'=U^\dagger KU$, then
    \[
    (K')^\dagger G'+G'K'
    =
    U^\dagger(K^\dagger G+GK)U,
    \qquad
    \operatorname{tr}K'=\operatorname{tr}K.
    \]
    Because $G$ is symmetric or Hermitian, we may therefore
    diagonalize it and write
    \[
    G=\operatorname{diag}(\lambda_1,\ldots,\lambda_d),
    \qquad \lambda_i\in\R.
    \]
    For $i\ne j$, take the trace-zero skew-adjoint matrix
    $K=E_{ij}-E_{ji}$. Since $K^\dagger=-K$, we obtain
    \[
    \begin{aligned}
        0
        &=K^\dagger G+GK
        =GK-KG\\
        &=(\lambda_i-\lambda_j)(E_{ij}+E_{ji}).
    \end{aligned}
    \]
    Thus all eigenvalues are equal, and $G=cI_d$ for some
    $c\in\R$. Since $d\geq2$, we may also take the
    trace-zero self-adjoint matrix $K=E_{11}-E_{22}$.
    Substituting $G=cI_d$ gives
    \[
    0=K^\dagger G+GK
    =2c(E_{11}-E_{22}),
    \]
    so $c=0$ and hence $G=0$. The annihilator of
    $\mathcal W$ is therefore trivial, proving
    \eqref{eq:rho-span}.

    We now return to $t$ and then to $T$. For arbitrary
    $\ell_0,\ldots,\ell_r\in V_d^*$,
    \eqref{eq:rho-span} gives a finite representation
    \[
    \ell_0=\sum_j a_j\rho_{K_j}u_j,
    \qquad
    a_j\in\R,\quad
    K_j\in\mathfrak{sl}_d(\F),\quad
    u_j\in V_d^*.
    \]
    Multilinearity and the vanishing relation from Step~2
    imply
    \[
    \begin{aligned}
        t(\ell_0,\ell_1,\ldots,\ell_r)
        &=\sum_j a_j
        t(\rho_{K_j}u_j,\ell_1,\ldots,\ell_r)\\
        &=0.
    \end{aligned}
    \]
    Thus $t=0$. Returning to
    \eqref{eq:annihilator-relation} and using $r\geq1$,
    we obtain
    \[
    T((\ell_0\cdots\ell_r)C)=0
    \qquad
    (\ell_0,\ldots,\ell_r\in V_d^*,\ C\in W_d).
    \]

    Finally, choose real bases $\xi_1,\ldots,\xi_m$
    of $V_d^*$ and $M_1,\ldots,M_q$ of $W_d$.
    The coefficients
    \[
    \xi_1^{\alpha_1}\cdots\xi_m^{\alpha_m}M_a,
    \qquad
    \alpha_1+\cdots+\alpha_m=r+1,
    \quad 1\leq a\leq q,
    \]
    with nonnegative integers $\alpha_1,\ldots,\alpha_m$,
    form a basis of
    $E_{r+1}=W_d\otimes_{\R}\Sym^{r+1}(V_d^*)$.
    Each is of the form $(\ell_0\cdots\ell_r)C$, so
    $T$ vanishes on this basis and hence $T=0$.
    It follows that $\mathcal S_{r+1}=E_{r+1}$,
    proving \eqref{eq:surjectivity}.
\end{proof}

Equivalently, the map
$V_d^*\otimes_{\R}E_r\to E_{r+1}$ sending
$\ell\otimes Q$ to $\mathcal B(R_\ell,Q)$ has full row rank.
Thus, finite real Gaussian elimination can express any prescribed
coefficient in $E_{r+1}$ as a finite sum of radial brackets.

\subsection{Completion of the Structural Results}

The two preceding lemmas establish the base case and the
	induction step, respectively.

	\begin{proof}[Proof of Theorem~\ref{thm:structure}]
	Each generator lies in $E_1$, and brackets add Gram degrees.
	Thus, $\mathfrak L^{\mathrm{att}}_0=\{0\}$ and
	$\mathfrak L^{\mathrm{att}}_r\subseteq E_r$ for $r\geq1$.
	Lemma~\ref{lem:degree-one} gives the reverse inclusion for
	$r=1$ and makes every $R_\ell$ available. Suppose inductively that
	$E_r\subseteq\mathfrak L^{\mathrm{att}}_r$. For any
	$P_{r+1}\in E_{r+1}$, Lemma~\ref{lem:surjective} gives a finite
	decomposition
	\begin{equation}\label{eq:inductive-decomposition}
		P_{r+1}=\sum_{j=1}^{J}c_j\mathcal B(R_{\ell_j},Q_j),
		\qquad Q_j\in E_r,\quad c_j\in\R.
	\end{equation}
	Each term is in the generated algebra by the induction hypothesis.
	Hence $E_{r+1}\subseteq\mathfrak L^{\mathrm{att}}_{r+1}$, proving
	equality in every positive degree. All expressions are finite.
	Finally, when $N\geq d$ coefficient evaluation is injective by
	Section~\ref{sec:model} and preserves brackets by
	\eqref{eq:coefficient-bracket}; the same equality then holds for
	distinct realized fields.
\end{proof}

\begin{proof}[Proof of Corollary~\ref{cor:rankone}]
	The base case in Lemma~\ref{lem:degree-one} uses only rank-one
	heads. Its radial coefficients and the induction in
	\eqref{eq:inductive-decomposition} therefore stay in the Lie
	algebra generated by rank-one heads.
\end{proof}

\begin{proof}[Proof of Corollary~\ref{cor:linear}]
	Feature-linear generators span $E_0$, while attention heads generate
	all $E_r$ for $r\geq1$. Formula \eqref{eq:bracket-formula} gives
	$\mathcal B(C,D)=CD-DC$ for $C,D\in E_0$ and
	$\mathcal B(E_0,E_r)\subseteq E_r$. Together with the positive-degree
	grading, this makes $\bigoplus_{r\geq1}E_r$ an ideal and proves the
	stated semidirect structure.
\end{proof}

\begin{proof}[Proof of Corollary~\ref{cor:dimensions}]
	Equation \eqref{eq:er} gives the dimension of each $E_r$, and the
	theorem identifies it with the generated component for $r\geq1$.
	Summing $\sum_{r\geq0}\binom{m+r-1}{r}z^r=(1-z)^{-m}$ and omitting
	or retaining the constant term gives the two Hilbert series.
\end{proof}

\begin{proof}[Proof of Proposition~\ref{prop:d1}]
	For $d=1$, write $G=g$ and take $P(g)=ag^r$, $Q(g)=bg^s$ with
	$a,b\in\F$. The coefficient bracket reduces to
	\begin{equation}\label{eq:d1-bracket}
		\mathcal B(P,Q)(g)
		=2\bigl(s\operatorname{Re}(a)b
		-r\operatorname{Re}(b)a\bigr)g^{r+s}.
	\end{equation}
	Over $\R$, $E_1$ is one-dimensional, so its self-bracket vanishes
	and no higher degree is generated. Over $\C$, degree-one
	coefficients are the real span of $g$ and $ig$;
	$\mathcal B(g,ig)=2ig^2$, and
	$\mathcal B(g,ig^r)=2r\,ig^{r+1}$ for $r\geq2$.
	Formula \eqref{eq:d1-bracket} also shows that brackets among the
	generated fields have no real component above degree one.
	Thus, the higher-degree components are exactly $i\R g^r$.
\end{proof}

\section{Exact Multi-Head Representation from Radial Lie Expressions}
\label{sec:finite-depth}

We now turn the structural results into exact network representations
of the polynomial fields
\[
F_P(X)=XP(X^\dagger X).
\]
The central idea is to convert an algebraic decomposition into a
computational procedure. The construction uses auxiliary feature
columns to store intermediate scalar-polynomial multiples of the
input, parallel rank-one attention heads to compute products of
these quantities, and a final linear output map to combine the
resulting feature blocks. The output map also supplies the constant
coefficient \(P(0)\), so every Gram polynomial is an admissible
target.

The construction proceeds through four stages. First, the degree-one
spanning result and radial bracket surjectivity from Section~\ref{sec:proof}
express every positive-degree coefficient as a finite real linear
combination of radial Lie words. Second, the explicit radial bracket
formula reduces each Lie word to two real scalar polynomials: one
multiplying its fixed matrix coefficient and the other multiplying
the identity matrix. Third, we show how to evaluate these scalar
polynomials in auxiliary feature blocks through a balanced
multiplication recursion using rank-one heads. Finally, we combine
the feature blocks associated with all Lie words through a linear
readout. This yields explicit bounds on depth, width, and head
count. A polynomial-degree lower bound establishes depth optimality
whenever the highest homogeneous component induces a nonzero
realized vector field.

\subsection{Network Architecture and the Algebraic Input}
\label{subsec:rl-architecture}

Let \(\mathbb F=\mathbb R\) or \(\mathbb C\), let \(d\geq2\), and
write
\[
X=[x_1,\ldots,x_d]\in\mathbb F^{N\times d},
\qquad N\geq1.
\]
Put \(G=X^\dagger X\), and retain the coefficient spaces
\(V_d,W_d,E_r\) defined in Section~2. All linear spans and linear
functionals are over \(\mathbb R\), including when
\(\mathbb F=\mathbb C\).

For a hidden width \(D\geq d\), the input is embedded as
\[
Z^{(0)}=[X,0]\in\mathbb F^{N\times D}.
\]
A multi-head residual layer has the form
\begin{equation}\label{eq:rl-layer}
Z^{(\ell+1)}
=
Z^{(\ell)}
+
\sum_{h=1}^{H_\ell}
Z^{(\ell)}A_h^{(\ell)}
\bigl(Z^{(\ell)\dagger}Z^{(\ell)}\bigr)
B_h^{(\ell)},
\end{equation}
where \(A_h^{(\ell)},B_h^{(\ell)}\in
M_D(\mathbb F)\) have rank one. All heads in a layer act on the
same incoming state. Thus, their contributions are computed in
parallel and added to a common residual update. The final output is
\begin{equation}\label{eq:rl-output}
\mathcal N(X)=Z^{(L)}C_{\mathrm{out}},
\qquad C_{\mathrm{out}}\in\mathbb F^{D\times d}.
\end{equation}
The depth \(L\) counts the attention layers, the width is \(D\), and
the total number of heads is
\[
H_{\mathrm{total}}=\sum_{\ell=0}^{L-1}H_\ell.
\]
The linear input embedding and output map are not counted as
attention layers. The construction changes only the feature width;
the token dimension \(N\) is preserved across all layers.

For the algebraic construction, all coefficient functions and Lie
brackets are defined on the original Gram space $V_d$.
The structural results established in Section~\ref{sec:proof}
provide two ingredients for the construction below.
First, rank-one attention-head coefficients span the entire
degree-one coefficient space. Second, radial brackets generate
every higher-degree homogeneous component. In particular,
\begin{equation}\label{eq:rl-generation-input}
    E_1
    =
    \operatorname{span}_{\mathbb R}
    \{\ell C:\ell\in V_d^*,\ C\in W_d\},
\end{equation}
and
\begin{equation}\label{eq:rl-radial-input}
    E_{r+1}
    =
    \operatorname{span}_{\mathbb R}
    \{\mathcal B(R_\ell,Q):
    \ell\in V_d^*,\ Q\in E_r\},
    \qquad r\geq1,
\end{equation}
where $R_\ell(G)=\ell(G)I_d$.

For a fixed \(C\in W_d\), recall also that
\begin{equation}\label{eq:rl-rho}
(\rho_C\ell)(G)=\ell(C^\dagger G+GC).
\end{equation}
Every \(\ell\) and \(\rho_C\ell\) appearing below is real-valued
on \(V_d\). The Lie-algebraic decomposition is used to establish the algebraic completeness of the target class. The exact network realization, however, is obtained through direct polynomial evaluation in auxiliary feature blocks, rather than through a finite-step approximation of Lie flows.

\subsection{Radial Lie Expressions and Their Explicit Form}
\label{subsec:rl-words}

For \(\ell_1,\ldots,\ell_r\in V_d^*\) and \(C\in W_d\), define a
radial Lie word recursively by
\begin{equation}\label{eq:rl-word}
W_1=\ell_1 C,
\qquad
W_k=\mathcal B(R_{\ell_k},W_{k-1}),
\qquad 2\leq k\leq r.
\end{equation}
Its length is \(r\), counting the degree-one coefficient
\(\ell_1 C\) and the \(r-1\) radial coefficients. Each additional
bracket introduces one new radial coefficient and raises the Gram
degree by exactly one. Thus, \(W_r\in E_r\).

\begin{lemma}[Decomposition into radial Lie words]
\label{lem:rl-decomposition}
The radial Lie words of length \(r\) span \(E_r\) over
\(\mathbb R\) for every \(r\geq1\). Consequently, every polynomial
\(P:V_d\to W_d\) of degree at most \(R\) has a finite decomposition
\begin{equation}\label{eq:rl-decomposition}
P=C_0+\sum_{j=1}^{J}a_jW_{r_j}^{(j)},
\qquad
C_0=P(0),\quad
a_j\in\mathbb R,\quad
1\leq r_j\leq R.
\end{equation}
\end{lemma}

\begin{proof}
For \(r\geq1\), let
\[
\mathcal W_r
:=
\operatorname{span}_{\mathbb R}
\{W_r:\ell_1,\ldots,\ell_r\in V_d^*,
\ C\in W_d\}.
\]
Every input in \eqref{eq:rl-word} has Gram degree one.
The grading therefore gives \(\mathcal W_r\subseteq E_r\).
For \(r=1\), the degree-one spanning identity
\eqref{eq:rl-generation-input} yields
\(\mathcal W_1=E_1\).

Suppose inductively that \(\mathcal W_r=E_r\).
By Lemma~\ref{lem:surjective}, any $Q\in E_{r+1}$
admits a finite decomposition
\[
Q=\sum_{\nu=1}^{K}
b_\nu\mathcal B(R_{\lambda_\nu},Q_\nu),
\qquad
b_\nu\in\mathbb R,\quad Q_\nu\in E_r.
\]
The induction hypothesis gives finite decompositions
\[
Q_\nu
=
\sum_{\mu=1}^{K_\nu}
c_{\nu\mu}W_r^{(\nu,\mu)},
\qquad c_{\nu\mu}\in\mathbb R.
\]
Real bilinearity of the bracket now gives
\[
Q=
\sum_{\nu=1}^{K}\sum_{\mu=1}^{K_\nu}
b_\nu c_{\nu\mu}
\mathcal B(R_{\lambda_\nu},W_r^{(\nu,\mu)}).
\]
Each bracket in this expression is a radial Lie word of length
\(r+1\). Hence \(E_{r+1}\subseteq\mathcal W_{r+1}\), and equality
follows.

Finally, write
\[
P=C_0+\sum_{r=1}^{R}P_r,
\qquad P_r\in E_r.
\]
Applying the spanning result in each degree gives the finite
decomposition \eqref{eq:rl-decomposition}.
\end{proof}

The preceding lemma establishes the existence of a finite radial
Lie decomposition, but does not yet provide a network that evaluates
it. We next derive an explicit scalar-polynomial representation of
each radial Lie word. The key observation is that every such word
has only two matrix-valued contributions: a scalar polynomial
multiplying its fixed matrix coefficient \(C\), and another scalar
polynomial multiplying the identity matrix. We encode these two
contributions by two real-valued polynomials.

\begin{lemma}[Explicit form of a radial Lie word]
\label{lem:rl-explicit}
For the word \eqref{eq:rl-word}, set
\begin{equation}\label{eq:rl-products}
f_r=\prod_{j=1}^{r}\ell_j,
\qquad
g_r=
\sum_{j=2}^{r}
(\rho_C\ell_j)
\prod_{\substack{1\leq k\leq r\\k\ne j}}\ell_k,
\end{equation}
with \(g_1=0\). Then \(W_1=f_1C\), and for \(r\geq2\),
\begin{equation}\label{eq:rl-explicit}
W_r=\alpha_rf_rC-\beta_rg_rI_d,
\qquad
\alpha_r=2^{r-1}(r-1)!,
\qquad
\beta_r=2^{r-2}(r-2)!.
\end{equation}
\end{lemma}

\begin{proof}
The radial bracket formula of Section~\ref{sec:proof} gives
\begin{equation}\label{eq:rl-radial-input}
\mathcal B(R_\ell,uC)
=
2n\ell uC-u(\rho_C\ell)I_d
\end{equation}
for every real-valued homogeneous polynomial \(u\) of degree \(n\).
In particular, since
\[
(\rho_{I_d}\ell)(G)
=
\ell(I_d^\dagger G+GI_d)
=
\ell(2G)
=
2\ell(G),
\]
we have
\begin{equation}\label{eq:rl-scalar-input}
\mathcal B(R_\ell,uI_d)
=
2(n-1)\ell uI_d.
\end{equation}

For \(r=2\), use \(u=\ell_1\) and \(n=1\) in
\eqref{eq:rl-radial-input}. This gives
\[
\begin{aligned}
W_2
&=\mathcal B(R_{\ell_2},\ell_1C)\\
&=2\ell_2\ell_1C-\ell_1(\rho_C\ell_2)I_d\\
&=2f_2C-g_2I_d,
\end{aligned}
\]
which is \eqref{eq:rl-explicit} because \(\alpha_2=2\)
and \(\beta_2=1\).

Suppose the formula holds for some \(r\geq2\).
The polynomials \(f_r,g_r\) are real-valued and homogeneous
of degree \(r\). Applying the two bracket identities separately,
we obtain
\[
\begin{aligned}
W_{r+1}
&=\mathcal B(R_{\ell_{r+1}},
       \alpha_rf_rC-\beta_rg_rI_d)\\
&=\alpha_r\mathcal B(R_{\ell_{r+1}},f_rC)
  -\beta_r\mathcal B(R_{\ell_{r+1}},g_rI_d)\\
&=2r\alpha_r\ell_{r+1}f_rC
  -\alpha_rf_r(\rho_C\ell_{r+1})I_d\\
&\qquad
  -2(r-1)\beta_r\ell_{r+1}g_rI_d.
\end{aligned}
\]
The constants satisfy
\[
2r\alpha_r=\alpha_{r+1},
\qquad
\alpha_r=2(r-1)\beta_r=\beta_{r+1}.
\]
Also, separating the last factor in \eqref{eq:rl-products}
yields
\[
\begin{aligned}
f_{r+1}&=\ell_{r+1}f_r,\\
g_{r+1}
&=\ell_{r+1}
\sum_{j=2}^{r}(\rho_C\ell_j)
\prod_{\substack{1\leq k\leq r\\k\ne j}}\ell_k\\
&\qquad
+(\rho_C\ell_{r+1})\prod_{k=1}^{r}\ell_k\\
&=\ell_{r+1}g_r+f_r(\rho_C\ell_{r+1}).
\end{aligned}
\]
Substituting these identities into the expression for \(W_{r+1}\)
gives
\[
W_{r+1}
=
\alpha_{r+1}f_{r+1}C
-\beta_{r+1}g_{r+1}I_d.
\]
This completes the induction.
\end{proof}

Thus, the entire matrix-valued Lie word is determined by two scalar
polynomials. This reduction is essential for the network construction:
scalar polynomial multiplication can be implemented using auxiliary
feature blocks, while the fixed matrix factors and numerical
coefficients can be applied by a final linear readout. Since the
remaining matrix factors \(C\), \(I_d\), and the scalar coefficients
\(\alpha_r,\beta_r\) can all be incorporated into that readout, it
suffices to compute and retain the two feature blocks
\[
Xf_r(G)
\qquad\text{and}\qquad
Xg_r(G).
\]
The next subsection constructs these blocks and quantifies the
required network resources.

\subsection{Parallel Realization of Products}
\label{subsec:rl-parallel}

A feature block is a group of \(d\) hidden columns. We use blocks
of the form \(Xu(G)\), where \(u\) is a real scalar polynomial.
All such scalar factors are real, including when the entries of
\(X\) are complex.

\begin{lemma}[Multiplication by a linear form]
\label{lem:rl-multiplication}
Suppose the hidden state contains three feature blocks
\(Xu_0(G)\), \(Xu_1(G)\), and \(Xu_2(G)\), with real scalar
polynomials \(u_0,u_1,u_2\). For any \(\ell\in V_d^*\), at most
\(d^2\) rank-one heads can write
\begin{equation}\label{eq:rl-block-product}
X\ell(G)u_0(G)u_1(G)u_2(G)
\end{equation}
into a new zero feature block, preserving every other block.
All heads use only the incoming state.
\end{lemma}

\begin{proof}
Under the real inner product
\((S,G)\mapsto\operatorname{tr}(SG)\) on symmetric or Hermitian
matrices, there is an \(S_\ell\in V_d\) such that
\(\ell(G)=\operatorname{tr}(S_\ell G)\).
Let $s_\ell=\operatorname{rank}S_\ell$. The spectral theorem gives
orthonormal eigenvectors $v_1,\ldots,v_{s_\ell}\in\F^d$ for the
nonzero eigenvalues $\lambda_1,\ldots,\lambda_{s_\ell}$ of $S_\ell$.
Thus
\[
S_\ell
=
\sum_{\mu=1}^{s_\ell}
\lambda_\mu v_\mu v_\mu^\dagger,
\qquad
s_\ell\leq d,\quad
\lambda_\mu\in\mathbb R\setminus\{0\},
\]
and hence
\[
\ell(G)
=
\sum_{\mu=1}^{s_\ell}
\lambda_\mu v_\mu^\dagger Gv_\mu.
\]
The spectral decomposition therefore expresses the arbitrary
real-linear Gram functional \(\ell\) as a sum of at most \(d\)
rank-one quadratic forms. Each such quadratic form can be
implemented by rank-one attention heads. If \(\ell=0\), no head
is required.

Let $Z\in\F^{N\times D}$ denote the incoming hidden state and let
$e_i^{(m)}$ be the $i$th standard basis vector of $\F^m$.
For an ordered list $I=(i_1,\ldots,i_d)$ of distinct indices in
$\{1,\ldots,D\}$, define
\[
E_I=[e_{i_1}^{(D)},\ldots,e_{i_d}^{(D)}]
\in\mathbb F^{D\times d}.
\]
Then \(ZE_I\) selects those columns and
\(E_I^\dagger E_I=I_d\). Let \(E_0,E_1,E_2\) select the source
blocks and \(E_T\) the new zero destination block. The three
source blocks are allowed to coincide because each head reads
the same incoming state. In contrast, the destination block must
be disjoint from all source blocks so that the residual update
does not overwrite any intermediate quantity. Thus,
\[
ZE_b=Xu_b,\qquad
ZE_T=0,\qquad
E_T^\dagger E_b=0,
\quad b=0,1,2.
\]
For each \(k=1,\ldots,d\) and
\(\mu=1,\ldots,s_\ell\), set
\[
A_{k\mu}
=
\lambda_\mu(E_0e_k^{(d)})(E_1v_\mu)^\dagger,
\qquad
B_{k\mu}
=
(E_2v_\mu)(E_Te_k^{(d)})^\dagger.
\]
Since \(\lambda_\mu\ne0\) and the selectors have orthonormal
columns, both outer products have nonzero factors and hence
rank one. Direct multiplication gives
\begin{align*}
ZA_{k\mu}(Z^\dagger Z)B_{k\mu}
&=\lambda_\mu(ZE_0e_k^{(d)})
\bigl[(ZE_1v_\mu)^\dagger(ZE_2v_\mu)\bigr]
(E_Te_k^{(d)})^\dagger\\
&=\lambda_\mu x_k u_0u_1u_2
(v_\mu^\dagger Gv_\mu)(E_Te_k^{(d)})^\dagger.
\end{align*}
The second equality uses the reality of \(u_1,u_2\).
Summing over \(k,\mu\) gives
\[
\sum_{k,\mu}ZA_{k\mu}(Z^\dagger Z)B_{k\mu}
=
X\ell(G)u_0u_1u_2E_T^\dagger.
\]
The right factor \(E_T^\dagger\) places the output only in the
destination columns. Every other column is therefore unchanged
by the residual update. There are at most
\(ds_\ell\leq d^2\) heads.
\end{proof}

The preceding lemma provides a basic multiplication operation:
given three previously computed scalar feature factors, one
additional Gram-linear form can be incorporated into their product
in a single residual layer. We next use this operation recursively
to compute both scalar polynomials in \eqref{eq:rl-products}.
The key is to partition their factors into at most three groups.
Each group defines a smaller pair of polynomials that can be
computed independently. Because the three computations share only
the original input block, they can be embedded into disjoint
auxiliary feature columns and executed in parallel.

\begin{lemma}[Products and correction terms]
\label{lem:rl-product-realization}
Let \(\ell_1,\ldots,\ell_r,\eta_1,\ldots,\eta_r\in V_d^*\),
where \(r\geq1\), and put
\begin{equation}\label{eq:rl-product-pair}
f=\prod_{j=1}^{r}\ell_j,
\qquad
g=\sum_{j=1}^{r}\eta_j
\prod_{\substack{1\leq k\leq r\\k\ne j}}\ell_k.
\end{equation}
Starting from \([X,0]\), a network can retain \(X\) and realize
\(Xf\) and \(Xg\) with
\[
L\leq h_r:=\left\lceil\log_3(2r+1)\right\rceil,
\qquad
D=d(1+2r),
\qquad
H_{\mathrm{total}}\leq d^2(3r-1).
\]
If \(\eta_1=0\), the head bound improves to
\begin{equation}\label{eq:rl-one-word-cost}
H_{\mathrm{total}}\leq d^2(3r-2).
\end{equation}
The original input block remains unchanged in every layer.
\end{lemma}

\begin{proof}
For an integer \(h\geq0\), set
\[
n_h=\frac{3^h-1}{2}.
\]
Then \(n_0=0\), \(n_1=1\), and
\(n_h=1+3n_{h-1}\). We prove by induction on \(h\) that the
asserted representation exists with at most \(h\) layers whenever
\(1\leq r\leq n_h\). The construction uses only the original input
block and \(2r\) additional blocks, and leaves every other column
unchanged. We also retain the following property throughout the
induction: each additional block is a destination in at most one
layer. Several heads in that layer may contribute to the same
block. Since all additional columns start at zero, every block not
yet used as a destination remains zero, while completed blocks and
the original input remain unchanged.

For \(h=1\), we have \(r=1\) and
\[
f=\ell_1,\qquad g=\eta_1.
\]
Use Lemma~\ref{lem:rl-multiplication} with
\(u_0=u_1=u_2=1\) to write \(X\ell_1\) and \(X\eta_1\)
into two distinct zero blocks. Both groups of heads read the
original block \(X\), so they can be used in one layer.
They require at most \(2d^2=d^2(3r-1)\) heads.
If \(\eta_1=0\), its output block stays zero and only
\(d^2=d^2(3r-2)\) heads are needed. This proves the base case.

Suppose the assertion holds for \(h-1\), and let
\(2\leq r\leq n_h\). Since
\[
r-1\leq n_h-1=3n_{h-1},
\]
partition \(\{2,\ldots,r\}\) into three disjoint sets
\(I_1,I_2,I_3\) with
\[
r_b:=|I_b|\leq n_{h-1},
\qquad b=1,2,3.
\]
For each group define
\[
f_b=\prod_{j\in I_b}\ell_j,
\qquad
g_b=\sum_{j\in I_b}\eta_j
\prod_{\substack{k\in I_b\\k\ne j}}\ell_k.
\]
For an empty group these definitions mean \(f_b=1\) and
\(g_b=0\). Let \(k\) be the number of nonempty groups.

For each nonempty \(I_b\), the induction hypothesis gives
\(Xf_b\) and \(Xg_b\) within \(h-1\) layers, using at most
\(2r_b\) additional blocks and \(d^2(3r_b-1)\) heads.
Assign separate additional columns to the three constructions.
For a nonempty group, let \(D_b=d(1+2r_b)\) and let
\(J_b\in\mathbb F^{D\times D_b}\) select the common original
block followed by that group's additional columns.
Then \(J_b^\dagger J_b=I_{D_b}\) and the local state is
\(Z_b=ZJ_b\).

The selector matrices allow a network constructed on a smaller
collection of feature columns to be embedded into a wider network
without changing the action of any local head. Specifically,
embed a local head \(A,B\in M_{D_b}(\mathbb F)\) by
\[
\widetilde A=J_bAJ_b^\dagger,\qquad
\widetilde B=J_bBJ_b^\dagger.
\]
The embedding preserves rank: for example,
\(A=J_b^\dagger\widetilde A J_b\) gives
\[
\operatorname{rank}A
\leq\operatorname{rank}\widetilde A
\leq\operatorname{rank}A,
\]
and the same argument applies to \(B\). Moreover, direct
multiplication gives
\begin{equation}\label{eq:rl-head-embedding}
\begin{aligned}
Z\widetilde A(Z^\dagger Z)\widetilde B
&=(ZJ_b)A
[J_b^\dagger(Z^\dagger Z)J_b]BJ_b^\dagger\\
&=Z_bA(Z_b^\dagger Z_b)BJ_b^\dagger.
\end{aligned}
\end{equation}
Thus, one embedded head performs exactly the local computation
and uses one head in the larger network. Its output is confined
to its assigned destination columns. The selectors share only
the original input columns, which are never destinations.
Hence the three constructions do not change one another's local
states and can be performed in parallel. A construction that
finishes earlier contributes no further heads while the other
groups continue to layer \(h-1\).

By the definitions of \(f\) and \(g\),
\begin{equation}\label{eq:rl-product-recursion}
\begin{aligned}
f&=\ell_1f_1f_2f_3,\\
g&=\eta_1f_1f_2f_3
+\ell_1g_1f_2f_3
+\ell_1f_1g_2f_3
+\ell_1f_1f_2g_3.
\end{aligned}
\end{equation}
The decomposition of \(g\) follows by separating the summand
indexed by \(1\) from the remaining summands and then grouping
those summands according to their partition sets
\(I_1,I_2,I_3\). More explicitly, the first term corresponds
to index \(1\). For \(j\in I_b\), its remaining contribution
has the form
\[
\ell_1
\left(
\eta_j\prod_{\substack{i\in I_b\\i\ne j}}\ell_i
\right)
\prod_{\substack{1\leq c\leq3\\c\ne b}}f_c.
\]
Summing first over \(j\in I_b\) and then over \(b\) gives
the last three terms in \eqref{eq:rl-product-recursion}.

At layer \(h\), use Lemma~\ref{lem:rl-multiplication} once
for \(Xf\) and once for each nonzero summand needed for \(Xg\).
Since all partial products have already been computed by layer
\(h-1\), these applications can be carried out simultaneously
in layer \(h\). An empty group contributes the original block
\(X\) for its factor \(f_b=1\) and contributes no term through
\(g_b=0\). The two final destination blocks are reserved outside
the columns assigned to the three groups. All preceding heads
have zero output in these columns, so both blocks are still
zero at layer \(h-1\). The heads for all terms can therefore be
placed in layer \(h\), with their outputs added in these blocks,
one for \(Xf\) and one for \(Xg\). This also preserves the
stated induction property.

The total number of feature blocks, including the original input blocks, is at most
\[
1+2\sum_{b=1}^{3}r_b+2
=1+2(r-1)+2=1+2r.
\]
Thus, the hidden width is \(D=d(1+2r)\).

We next count the attention heads. By the induction hypothesis,
the three parallel subnetworks use at most
\[
\begin{aligned}
H_{\mathrm{previous}}
&\leq d^2\sum_{I_b\ne\varnothing}(3r_b-1)\\
&=d^2\bigl(3(r-1)-k\bigr),
\end{aligned}
\]
where \(k\) is the number of nonempty groups.

It remains to count the heads in the final layer. By
Lemma~\ref{lem:rl-multiplication}, one group of at most \(d^2\)
rank-one heads suffices for each required product. The first
polynomial \(f\) requires one such group. The polynomial \(g\)
requires at most one group for the term
\(\eta_1f_1f_2f_3\) and one additional group for each nonempty
set \(I_b\). Hence the final layer uses at most
\[
H_{\mathrm{last}}\leq d^2(k+2)
\]
heads. Combining the two contributions gives
\[
\begin{aligned}
H_{\mathrm{total}}
&\leq H_{\mathrm{previous}}+H_{\mathrm{last}}\\
&\leq d^2\bigl(3(r-1)-k+k+2\bigr)\\
&=d^2(3r-1).
\end{aligned}
\]

If \(\eta_1=0\), the first correction term vanishes and requires
no attention heads. The final layer then uses at most
\(d^2(k+1)\) heads, so
\[
\begin{aligned}
H_{\mathrm{total}}
&\leq d^2\bigl(3(r-1)-k+k+1\bigr)\\
&=d^2(3r-2).
\end{aligned}
\]
This proves both head-count bounds.

\end{proof}

\subsection{Completion of the Representation Theorem}
\label{subsec:rl-main}

We can now combine the scalar-polynomial construction with the
radial Lie decomposition. The assumption \(J\geq1\) below excludes
the trivial constant-only case, which can be represented directly
by the linear output map without any attention layer.

\begin{theorem}[Representation controlled by radial Lie length]
\label{thm:rl-main}
Let \(d\geq2\) and \(\mathbb F=\mathbb R\) or \(\mathbb C\).
Suppose \(P\) has a radial Lie decomposition
\eqref{eq:rl-decomposition} with \(J\geq1\). Put
\[
S=\sum_{j=1}^{J}r_j,
\qquad
R_*=\max_{1\leq j\leq J}r_j.
\]
There is a multi-head residual network of the form
\eqref{eq:rl-layer}--\eqref{eq:rl-output} satisfying
\begin{equation}\label{eq:rl-main-resources}
L\leq\left\lceil\log_3(2R_*+1)\right\rceil,
\qquad
D=d(1+2S),
\qquad
\sum_{\ell=0}^{L-1}H_\ell\leq d^2(3S-2J),
\end{equation}
whose output obeys the exact identity
\begin{equation}\label{eq:rl-main-identity}
\mathcal N(X)=XP(X^\dagger X)
\qquad
\text{for every }X\in\mathbb F^{N\times d}
\text{ and every }N\geq1.
\end{equation}
Every attention head has rank-one flanking matrices.
The architecture and parameters may depend on the chosen
decomposition, but are independent of the token count \(N\).
\end{theorem}

\begin{proof}
For the \(j\)th word, let
\(\ell_1^{(j)},\ldots,\ell_{r_j}^{(j)}\) be its linear forms,
and let \(C_j\) be its constant matrix. Define
\[
\eta_1^{(j)}=0,\qquad
\eta_k^{(j)}=\rho_{C_j}\ell_k^{(j)}
\quad(2\leq k\leq r_j).
\]
For each \(k\geq2\), the correction functional
\(\eta_k^{(j)}\) is a real-valued linear functional on \(V_d\),
because \(C_j^\dagger G+GC_j\) is Hermitian (or symmetric)
whenever \(G\in V_d\).

Lemma~\ref{lem:rl-product-realization} supplies the blocks
\[
Xf_j,\qquad Xg_j,
\]
where \(f_j,g_j\) are the scalar polynomials in the explicit
formula for \(W_{r_j}^{(j)}\). It uses at most \(h_{r_j}\)
layers, \(2r_j\) additional feature blocks, and
\(d^2(3r_j-2)\) heads.

Use one common original block \(X\) and assign separate
additional blocks to the \(J\) representations. The width is
\[
D=d\left(1+2\sum_{j=1}^{J}r_j\right)=d(1+2S).
\]
Embed each representation using its column selector and
\eqref{eq:rl-head-embedding}. The identity shows that each
embedded head reads exactly the local state, preserves its
rank-one form, and contributes one head to the total. At each
layer, take the union of these heads. Different representations
write to disjoint additional columns, while their shared original
block is never changed. This allows all \(J\) Lie words to be
evaluated in parallel, with the final linear readout combining
their contributions. A completed representation contributes no
further heads, so its computed blocks are preserved.

The resulting depth and head count satisfy
\[
\begin{aligned}
L
&\leq\max_{1\leq j\leq J}h_{r_j}
=\left\lceil\log_3(2R_*+1)\right\rceil,\\
\sum_{\ell=0}^{L-1}H_\ell
&\leq d^2\sum_{j=1}^{J}(3r_j-2)
=d^2(3S-2J).
\end{aligned}
\]

It remains to specify the output matrix. The final readout
reconstructs each matrix-valued Lie word from its two scalar
feature blocks and then sums all weighted words together with
the constant component. For this purpose set
\(\alpha_1=1\) and \(\beta_1=0\), so the formula
\[
W_{r_j}^{(j)}
=
\alpha_{r_j}f_jC_j-\beta_{r_j}g_jI_d
\]
holds also for words of length one. Let
\(E_X,E_{f,j},E_{g,j}\in\mathbb F^{D\times d}\)
select the original block and the two final blocks for word \(j\).
Hence
\[
Z^{(L)}E_X=X,\qquad
Z^{(L)}E_{f,j}=Xf_j,\qquad
Z^{(L)}E_{g,j}=Xg_j.
\]
Choose
\[
C_{\mathrm{out}}
=
E_XC_0+
\sum_{j=1}^{J}a_j
\left(
\alpha_{r_j}E_{f,j}C_j
-\beta_{r_j}E_{g,j}
\right).
\]
Then
\[
\begin{aligned}
Z^{(L)}C_{\mathrm{out}}
&=XC_0+
\sum_{j=1}^{J}a_j
\left(
\alpha_{r_j}Xf_jC_j-\beta_{r_j}Xg_j
\right)\\
&=XC_0+\sum_{j=1}^{J}a_jXW_{r_j}^{(j)}(G)\\
&=XP(G).
\end{aligned}
\]
All heads have rank-one flanking matrices by
Lemma~\ref{lem:rl-multiplication}.
The construction uses only the chosen linear forms and fixed
feature selectors. It is therefore independent of the token
count \(N\), and the identities hold for every \(X\).
\end{proof}

Lemma~\ref{lem:rl-decomposition} makes the theorem applicable
to every Gram polynomial. For a target of degree at most \(R\),
it supplies a finite decomposition with \(R_*\leq R\).
If \(P\) is constant, the linear output \(XP(0)\) requires no
attention layer. There is no condition \(P(0)=0\).

Algorithm~\ref{alg:rl-network-construction} summarizes the parameter
construction from a supplied radial Lie decomposition.
It calls $\operatorname{BuildPair}$ in
Algorithm~\ref{alg:rl-build-pair} to construct each product pair.
That recursive algorithm uses $\operatorname{AddProductHeads}$
in Algorithm~\ref{alg:rl-add-product-heads} for individual products.
It constructs the network before evaluating any input $X$;
the token count $N$ is not an input to the algorithm.
The coefficients $\alpha_r,\beta_r$ are those in
\eqref{eq:rl-explicit}, with $\alpha_1=1$ and $\beta_1=0$.

\begin{algorithm}[t]
\small
\DontPrintSemicolon
\SetKwFunction{RLBuildPair}{BuildPair}
\caption{Exact network construction from a radial Lie decomposition}
\label{alg:rl-network-construction}
\KwIn{$d\geq2$, $\mathbb F\in\{\mathbb R,\mathbb C\}$, and a supplied
decomposition $P=C_0+\sum_{j=1}^J a_jW_{r_j}^{(j)}$,
specified by $C_0$ and
$\{a_j,C_j,\ell_1^{(j)},\ldots,\ell_{r_j}^{(j)}\}_{j=1}^J$.}
\KwOut{Width $D$, depth $L$, head lists
$\mathcal H_0,\ldots,\mathcal H_{L-1}$, and readout $C_{\mathrm{out}}$.}
$S\leftarrow\sum_{j=1}^Jr_j$; $D\leftarrow d(1+2S)$;
$L\leftarrow0$\;
Initialize an empty map of layer-indexed head lists $\mathcal H$;
missing lists are empty\;
Let $E_X$ select the original block; reserve pairwise disjoint pools
of $2r_j$ zero auxiliary blocks, with an allocator $\mathcal P_j$ for each pool\;
$C_{\mathrm{out}}\leftarrow E_XC_0$\;
\For{$j=1,\ldots,J$}{
  $\eta_1^{(j)}\leftarrow0$;
  $\eta_k^{(j)}\leftarrow\rho_{C_j}\ell_k^{(j)}$
  for $2\leq k\leq r_j$\;
  $(E_{f,j},E_{g,j},h_j)\leftarrow$
  \RLBuildPair{$\{1,\ldots,r_j\};\ell^{(j)},\eta^{(j)},\mathcal P_j$}\;
  $L\leftarrow\max\{L,h_j\}$\;
  $C_{\mathrm{out}}\leftarrow C_{\mathrm{out}}
  +a_j(\alpha_{r_j}E_{f,j}C_j-\beta_{r_j}E_{g,j})$\;
}
\Return{$(D,L,\{\mathcal H_\ell\}_{\ell=0}^{L-1},C_{\mathrm{out}})$}\;
\end{algorithm}

\begin{algorithm}[t]
\small
\DontPrintSemicolon
\SetKwFunction{RLBuildPair}{BuildPair}
\SetKwFunction{RLAddProductHeads}{AddProductHeads}
\caption{BuildPair: balanced recursive construction of a product pair}
\label{alg:rl-build-pair}
\KwIn{An index set $I$; real-linear forms $(\ell_i,\eta_i)$;
a shared mutable block allocator $\mathcal P$;
the shared context $D,E_X,\mathcal H$.}
\KwOut{A triple $(E_f,E_g,h)$, with $E_g=\bot$ if $I=\varnothing$;
$\mathcal P$ and $\mathcal H$ are updated in place.}
\If{$I=\varnothing$}{
  \Return{$(E_X,\bot,0)$}\;
}
Set $p=\min I$; partition $I\setminus\{p\}$ into
$I_1,I_2,I_3$ whose sizes differ by at most one\;
\For{$b=1,2,3$}{
  $(E_{f,b},E_{g,b},h_b)\leftarrow$
  \RLBuildPair{$I_b;\ell,\eta,\mathcal P$}\;
}
Take two unused blocks from $\mathcal P$, with selectors $E_f,E_g$,
and advance its shared cursor\;
$h\leftarrow1+\max\{h_1,h_2,h_3\}$\;
\RLAddProductHeads{$\ell_p;E_{f,1},E_{f,2},E_{f,3};E_f;h$}\;
\RLAddProductHeads{$\eta_p;E_{f,1},E_{f,2},E_{f,3};E_g;h$}\;
\For{$b=1,2,3$ with $I_b\neq\varnothing$}{
  $(E_0,E_1,E_2)\leftarrow(E_{f,1},E_{f,2},E_{f,3})$;
  $E_{b-1}\leftarrow E_{g,b}$\;
  \RLAddProductHeads{$\ell_p;E_0,E_1,E_2;E_g;h$}\;
}
\Return{$(E_f,E_g,h)$}\;
\end{algorithm}

\begin{algorithm}[t]
\small
\DontPrintSemicolon
\caption{AddProductHeads: rank-one parameters for a product}
\label{alg:rl-add-product-heads}
\KwIn{A real-linear form $\ell(G)=\operatorname{tr}(S_\ell G)$
with $S_\ell\in V_d$; source selectors $E_0,E_1,E_2$ or $\bot$;
a destination selector $E_T$; a depth $h\geq1$;
the shared map $\mathcal H$.}
\KwOut{The head list $\mathcal H_{h-1}$, updated in place.}
\If{$\ell=0$ or some $E_b=\bot$, $b\in\{0,1,2\}$}{
  \Return{$\mathcal H_{h-1}$}\;
}
Let $e_k^{(d)}$ denote the $k$th standard basis vector of $\F^d$\;
Compute $S_\ell=\sum_{\mu=1}^{s_\ell}
\lambda_\mu v_\mu v_\mu^\dagger$, using orthonormal eigenvectors
and only nonzero real eigenvalues\;
\For{$\mu=1,\ldots,s_\ell$ and $k=1,\ldots,d$}{
  $A_{k\mu}\leftarrow
  \lambda_\mu(E_0e_k^{(d)})(E_1v_\mu)^\dagger$\;
  $B_{k\mu}\leftarrow(E_2v_\mu)(E_Te_k^{(d)})^\dagger$\;
  Append $(A_{k\mu},B_{k\mu})$ to $\mathcal H_{h-1}$
  without removing repeated pairs\;
}
\Return{$\mathcal H_{h-1}$}\;
\end{algorithm}

\subsection{Optimality of Depth}
\label{subsec:rl-depth-lower-bound}

Polynomial-degree growth under stacked attention also provides
a general obstruction to exact representation. The lower bound
below applies to arbitrary finite widths and head counts in our
residual architecture. Combined with the exact construction above,
it determines the minimum depth for targets whose highest
homogeneous component induces a nonzero realized vector field.

\begin{proposition}[Degree lower bound]
\label{prop:rl-depth-lower-bound}
Every network with linear input and output maps and \(L\)
multi-head residual layers \eqref{eq:rl-layer} has real state
degree at most \(3^L\), for any finite width and finite head
counts.

Suppose the highest homogeneous part \(P_R\) of a target
coefficient induces a nonzero realized field
\[
X\mapsto XP_R(X^\dagger X).
\]
Exact representation of \(F_P\) then requires
\begin{equation}\label{eq:rl-depth-lower-bound}
L\geq\left\lceil\log_3(2R+1)\right\rceil.
\end{equation}
\end{proposition}

\begin{proof}
The linear embedding has degree at most one in the real
input coordinates. If the incoming entries have degree at
most \(n\), then their Gram entries have degree at most \(2n\),
and every attention head has degree at most \(3n\).
Summing heads and adding the residual state does not increase
this bound. Induction and the linear output map give degree
at most \(3^L\). This argument also applies over \(\mathbb C\),
using real and imaginary input coordinates.

For the target, decompose
\[
P=\sum_{r=0}^{R}P_r
\]
into homogeneous Gram degrees. For real \(t\),
\[
F_P(tX)
=
\sum_{r=0}^{R}t^{2r+1}XP_r(X^\dagger X).
\]
The assumed nonzero highest component makes the state degree
exactly \(2R+1\). Thus, any network representing it exactly
must satisfy
\[
2R+1\leq3^L,
\]
which is equivalent to \eqref{eq:rl-depth-lower-bound}.
\end{proof}

When \(N\geq d\), the nonzero-highest-component hypothesis holds
for every nonzero formal \(P_R\). Otherwise, full-column-rank
inputs would imply that \(P_R\) vanishes on the open
positive-definite cone, forcing the polynomial \(P_R\) to be
identically zero. For a target of formal degree exactly \(R\),
the homogeneous decomposition in Lemma~\ref{lem:rl-decomposition}
uses \(R_*=R\). Thus, Theorem~\ref{thm:rl-main} attains the
minimum attention depth when \(N\geq d\). For \(N<d\), the lower
bound depends on the degree of the realized field, since a formal
highest-degree component may vanish on rank-constrained Gram
matrices.

The width and head-count bounds concern the specified radial Lie
decomposition, whose total length is \(S\). A different
decomposition may give a different value of \(S\). The generation
result guarantees a finite decomposition, but does not guarantee
that \(S\) is small.

\section{Experiments}
\label{sec:experiments}

We assess exact representation using structured real-valued
targets with \(d=10\) and \(100\), and random polynomial
targets with \(d=2\). We then examine training from random
initialization on the structured targets.

\subsection{Structured Targets and Setup}
\label{exp:targets}

The following structured target is used in the explicit
construction of Section~\ref{exp:structured-construction} and
the training experiments of Section~\ref{exp:training}.
Write \(X=[X_1,\ldots,X_d]\) and \(G=X^\top X\).
For \(d\in\{10,100\}\) and \(N=d\), we sample
\[
X=Q\operatorname{diag}(a),
\]
where the columns of \(Q\) are independent Gaussian vectors
normalized to unit norm, and the entries of $a=(a_1,\ldots,a_d)$
are drawn independently from $\operatorname{Unif}[0.6,1.4]$.
For $i=1,\ldots,d$, let $k(i)=1+(i\bmod d)$ be the cyclic successor
of $i$. Estimate the mean $\mu_i$ and standard deviation $s_i$
of $G_{ii}$ and the root mean square $\tau_i$ of $G_{i,k(i)}$
on the training set. Define
\begin{equation}
z_i=\frac{G_{ii}-\mu_i}{s_i},\qquad
h_i=\frac{G_{i,k(i)}}{\tau_i},\qquad
p_i(G)=\frac12z_i+z_i z_{k(i)}+h_i^2-1.
\label{exp:coefficient}
\end{equation}
The terms involve individual column energies, coupled
neighboring energies, and squared cross-feature inner products.
Collect the coefficients in $p(G)=(p_1(G),\ldots,p_d(G))$.

For $b=1,\ldots,n_{\mathrm{train}}$, let $X_b$ denote the $b$th of the
$n_{\mathrm{train}}$ training inputs and let $G_b=X_b^\top X_b$
be its Gram matrix. We subtract the best feature-linear fit and
normalize the remaining target.
\begin{equation}
\begin{aligned}
C_{\mathrm{lin}}
&=\arg\min_{C\in\R^{d\times d}}\sum_{b=1}^{n_{\mathrm{train}}}
\left\|X_b\operatorname{diag}(p(G_b))-X_bC\right\|_F^2,\\
F_*(X)
&=\sigma^{-1}X
\left[\operatorname{diag}(p(G))-C_{\mathrm{lin}}\right].
\end{aligned}
\label{exp:teacher}
\end{equation}
The scale $\sigma>0$ gives $F_*$ unit mean squared Frobenius
norm on the training set. All fitted quantities are held fixed
during testing. For these structured targets, we report
normalized mean squared error (NMSE): total squared Frobenius
error divided by total target energy. The zero predictor has
NMSE one.

The coefficient of \(F_*\) has Gram degree \(R=2\), so the field has
state degree five. Proposition~\ref{prop:rl-depth-lower-bound}
therefore requires at least
\(\lceil\log_3 5\rceil=2\) attention layers for exact
representation.

\subsection{Verification of Exact Representations}
\label{exp:construction}

We verify a direct construction for the structured targets and
the radial Lie construction for random polynomial coefficients.
Both experiments use constructively specified parameters
without training.

\subsubsection{Structured Targets}
\label{exp:structured-construction}

A rank-one head can add \(Z_a\langle Z_b,Z_c\rangle\) to a
selected output column. Starting from \([X,0,0,0]\), the
first layer preserves \(X\) and constructs
\[
U_i=X_iG_{ii},\qquad
V_i=X_iG_{k(i),k(i)},\qquad
W_i=X_iG_{i,k(i)}.
\]
Expand \(p_i(G)\) as
\begin{equation}
\begin{aligned}
p_i(G)
={}&c_{0i}+c_{1i}G_{ii}+c_{2i}G_{k(i),k(i)}\\
&+c_{12i}G_{ii}G_{k(i),k(i)}+c_{hi}G_{i,k(i)}^2.
\end{aligned}
\label{exp:expanded}
\end{equation}
The second layer and linear readout are
\begin{equation}
\begin{aligned}
U'_i
&=U_i+\frac{c_{12i}}{c_{1i}}U_iG_{k(i),k(i)},\\
V'_i
&=V_i+\frac{c_{hi}}{c_{2i}}W_iG_{i,k(i)},\\
\widehat F_i
&=\sigma^{-1}
\left[c_{0i}X_i+c_{1i}U'_i+c_{2i}V'_i
-(XC_{\mathrm{lin}})_i\right]\\
&=F_*(X)_i.
\end{aligned}
\label{exp:constructed-output}
\end{equation}
These updates require \(c_{1i},c_{2i}\ne0\). If either
coefficient vanishes, additional feature blocks can store the
higher-degree monomials separately.

The construction has width \(D=4d\), with \(H_1=3d\) and
\(H_2=2d\) rank-one heads, and attains the depth lower bound.
Table~\ref{tab:exp:construction} reports errors against
an independent target evaluation on \(20\) independent inputs
per dimension. The maximum entrywise error is
\[
E_{\max}
=\max_{b,n,i}
\left|\widehat F(X_b)_{ni}-F_*(X_b)_{ni}\right|,
\]
where the maximum is taken over the \(20\) inputs and all
token and feature indices. The errors are at the scale of
floating-point rounding; the exact identity follows from
\eqref{exp:constructed-output}.

\begin{table}[t]
\centering
\begin{tabular}{ccccccc}
\toprule
\(d\) & \(D\) & \(H_1\) & \(H_2\) & \(L\) & NMSE
& Maximum entrywise error \\
\midrule
\(10\)  & \(40\)  & \(30\)  & \(20\)  & \(2\)
& \(4.14\times10^{-31}\) & \(4.44\times10^{-16}\) \\
\(100\) & \(400\) & \(300\) & \(200\) & \(2\)
& \(8.59\times10^{-31}\) & \(1.94\times10^{-16}\) \\
\bottomrule
\end{tabular}
\caption{Explicit two-layer rank-one construction for the
structured target. \(H_1,H_2\) are the active head counts in
the two layers, with \(H_1+H_2=5d\).}
\label{tab:exp:construction}
\end{table}

\subsubsection{Random Polynomial Targets}
\label{exp:radial-validation}

We test the complete construction from polynomial coefficients
to network parameters with real features and \(d=2\).
Write $\xi(G)=(G_{11},G_{22},G_{12})$ for the independent Gram
coordinates. For a multi-index
$\alpha=(\alpha_1,\alpha_2,\alpha_3)\in\mathbb N_0^3$, set
$|\alpha|=\alpha_1+\alpha_2+\alpha_3$ and
$\xi(G)^\alpha=\prod_{i=1}^3\xi_i(G)^{\alpha_i}$.
For each Gram degree $R\in\{1,2,3,4,5\}$, we generate $20$
targets of the form
\begin{equation}
P(G)=C_0+\sum_{r=1}^{R}\ \sum_{|\alpha|=r}
\xi(G)^\alpha C_\alpha,
\qquad C_0,C_\alpha\in\mathbb R^{2\times2}.
\label{exp:radial-target}
\end{equation}
For ten dense targets, the entries of \(C_\alpha\) are
independent uniform samples from \(\{\pm1,\pm2,\pm3\}\).
For ten sparse targets, sampled entries are additionally set
to zero independently with probability \(0.8\). If all
degree-\(R\) coefficients vanish, one entry is set to one,
ensuring formal degree exactly \(R\). The entries of \(C_0\)
are independent uniform samples from \(\{-3,-2,\ldots,3\}\).

Starting from \(\xi_iE_{ab}\), we recursively form candidate
radial Lie words and select a basis in the monomial coordinates
of \(E_r\). We then solve the target coefficient systems using
exact rational arithmetic.\footnote{Independent columns are
selected by Gaussian elimination modulo \(1{,}000{,}003\).
}
The candidate coefficient matrices have full row rank
\(\dim E_r=12,24,40,60,84\) for \(r=1,\ldots,5\),
respectively. All \(100\)
target decompositions have exactly zero coefficient residual.

Algorithms~\ref{alg:rl-network-construction}--\ref{alg:rl-add-product-heads}
convert each decomposition into a residual attention network
and linear readout. Its parameters are held fixed across
\(N\in\{1,2,4\}\). For each \(N\) and
\(s\in\{0.5,1,2\}\), we draw two inputs with independent
Gaussian entries of mean zero and variance \(s^2/N\), giving
\(1{,}800\) evaluations in total. We compare the float64
network output with an independent monomial evaluation of
\(XP(X^\top X)\), using
\[
\begin{aligned}
\varepsilon_{\mathrm{abs}}(X)
&=\|\mathcal N(X)-XP(X^\top X)\|_F,\\
\varepsilon_{\mathrm{rel}}(X)
&=\frac{\varepsilon_{\mathrm{abs}}(X)}
{\|XP(X^\top X)\|_F}.
\end{aligned}
\]
All evaluations satisfy the error tolerance.\footnote{The
criterion is \(\varepsilon_{\mathrm{abs}}(X)\leq
10^{-11}+10^{-10}\|XP(X^\top X)\|_F\). Relative errors are
reported for target norms above \(10^{-10}\), which holds
for all random-target inputs.}
Table~\ref{tab:exp:radial-validation} reports the maximum
errors and resources. Relative errors remain below
\(10^{-14}\); the larger absolute errors at higher degrees
accompany larger target magnitudes. Every generated network
satisfies the resource bounds in Theorem~\ref{thm:rl-main}.
For \(N\geq d=2\), the depths attain the lower bound in
Proposition~\ref{prop:rl-depth-lower-bound}. The resource
costs depend on the selected decompositions.

\begin{table}[t]
\centering
\begin{tabular}{rrrrrr}
\toprule
\(R\) & \(L\) & \(D_{\max}\)
& \(H_{\mathrm{total},\max}\)
& \(\max\varepsilon_{\mathrm{rel}}\)
& \(\max\varepsilon_{\mathrm{abs}}\) \\
\midrule
\(1\) & \(1\) & \(50\) & \(32\)
& \(7.04\times10^{-16}\) & \(6.36\times10^{-14}\) \\
\(2\) & \(2\) & \(242\) & \(268\)
& \(1.93\times10^{-15}\) & \(1.85\times10^{-12}\) \\
\(3\) & \(2\) & \(706\) & \(938\)
& \(3.05\times10^{-15}\) & \(1.41\times10^{-10}\) \\
\(4\) & \(2\) & \(1638\) & \(2392\)
& \(4.68\times10^{-15}\) & \(4.66\times10^{-9}\) \\
\(5\) & \(3\) & \(3274\) & \(5076\)
& \(9.52\times10^{-15}\) & \(1.17\times10^{-6}\) \\
\bottomrule
\end{tabular}
\caption{Radial Lie construction for random real-valued targets
with \(d=2\). Each row uses \(20\) targets and \(360\) input
evaluations. All targets in a row have the same depth \(L\).
Width, total head count, and the two error measures are
maximized separately.}
\label{tab:exp:radial-validation}
\end{table}

\subsection{Random-initialization Training}
\label{exp:training}

For the structured target \eqref{exp:teacher}, we examine
whether exact representability translates into successful
optimization from random initialization. All networks in this
subsection have width \(D=4d\) and \(H\) heads per layer,
giving \(LH\) heads in total. At \(d=10\) and \(L=2\),
we compare \(H=40\) rank-one heads, \(H=40\) unrestricted
heads, and \(H=2\) unrestricted heads per layer.

The \(40\)-head unrestricted model is initialized from the
paired rank-one model. For each head $h$ in each layer, let
$u_h,v_h,s_h,t_h\in\R^D$ be its rank-one factors. We set
\[
A_h=u_hv_h^\top,\qquad B_h=s_ht_h^\top,
\]
and copy the rank-one model's readout. The initial functions therefore agree
up to floating-point precision, while the unrestricted matrices
can change rank during training. This architecture admits the
explicit realization in Section~\ref{exp:structured-construction}.
The two-head unrestricted model matches the rank-one model's
parameter count, but its exact representability is not established
here. At \(d=100\), we compare the parameter-matched models
at depths two and three, without a same-head control.

\begin{table}[!t]
\centering
\small
\setlength{\tabcolsep}{4pt}
\renewcommand{\arraystretch}{1.12}

\begin{tabular*}{\linewidth}{@{\extracolsep{\fill}}rrlrrrr@{}}
\toprule
& & & & & \multicolumn{2}{c}{Median NMSE $\downarrow$} \\
\cmidrule(lr){6-7}
$d$ & $L$ & Head type & $H$ & Params. (k) & Train & ID test \\
\midrule
10 & 2 & Rank-one & 40 & 13.2 & $0.00614$ & $0.00591$ \\
10 & 2 & Unrestricted & 40 & 256.4 & $0.0147$ & $0.0144$ \\
10 & 2 & Unrestricted & 2 & 13.2 & $0.520$ & $0.541$ \\
\addlinespace[4pt]
100 & 2 & Rank-one & 400 & 1320 & $0.188$ & $0.865$ \\
100 & 2 & Unrestricted & 2 & 1320 & $0.841$ & $0.883$ \\
\addlinespace[4pt]
100 & 3 & Rank-one & 400 & 1960 & $0.125$ & $0.888$ \\
100 & 3 & Unrestricted & 2 & 1960 & $0.679$ & $0.835$ \\
\bottomrule
\end{tabular*}

\caption{Selected training controls at the fixed 8,000-update endpoint.}
\label{tab:exp:random}
\end{table}

Let $\mathcal I$ be the index set of a mini-batch, with $X_b$
the input of sample $b\in\mathcal I$. Write $\theta$ for the
trainable parameters and $\mathcal N_\theta$ for the corresponding
network. Each model minimizes the mean squared Frobenius loss
\[
\mathcal L_{\mathcal I}(\theta)
=\frac{1}{|\mathcal I|}
\sum_{b\in\mathcal I}
\left\|\mathcal N_\theta(X_b)-F_*(X_b)\right\|_F^2.
\]
The loss sums over token and feature coordinates and averages
over examples. We use Adam with
\((\beta_1,\beta_2)=(0.9,0.999)\), \(\epsilon=10^{-8}\),
zero weight decay, and gradient-norm clipping at \(10\) for
each model.

Learning rates are selected independently for each configuration
from the dimension-specific grids
\[
\begin{aligned}
d=10:&\quad
\{10^{-4},3\times10^{-4},10^{-3},3\times10^{-3}\},\\
d=100:&\quad
\{3\times10^{-5},10^{-4},3\times10^{-4},10^{-3}\}.
\end{aligned}
\]
Each candidate uses two pilot initializations, trained for \(2{,}000\) updates on
\(8{,}192\) matrices and evaluated on an independent
\(1{,}024\)-matrix validation set. We select the rate with
the lowest median final validation NMSE, breaking ties in
favor of the smaller rate. The selected rates, shown in
Table~\ref{tab:exp:random}, remain fixed during primary training.

Primary runs use five new initializations,
\(8{,}192\) training matrices, \(8{,}000\) Adam updates,
and batch size \(64\). Training and training labels use
float32. We evaluate the fixed final weights using float64
inference and float64 reference targets on a separate
\(2{,}048\)-matrix in-distribution (ID) test set, without early
stopping or test-based selection.
Table~\ref{tab:exp:random} reports median errors across the
five initializations, conditional on the shared training data.

At \(d=10\), matching the head count substantially narrows
the performance gap observed under parameter matching. At
\(d=100\), rank-one models have lower training NMSE at both
depths, while their ID test errors are comparable at depth two
and higher at depth three. These comparisons are specific to
the tested parameterizations and training budget and do not
establish general rank-one superiority. Depth also changes the
parameter count.

\section{Related Work}\label{sec:related-work}

The expressive power of attention architectures has been studied
from several complementary perspectives. Universal approximation
results characterize the ability of Transformers to approximate
broad classes of sequence-to-sequence functions
\citep{yun2020}, while subsequent work investigates depth--width
tradeoffs and structural limitations through separation rank and
embedding-rank constraints \citep{levine2020,wies2021}.
Polynomial representations have also been used to study the
expressivity and learnability of linear attention and related
sequence architectures \citep{yau2025,cohenkarlik2026}.
These works provide important foundations for understanding
attention expressivity, but do not characterize the complete
graded Lie algebra generated by unnormalized attention updates.

A particularly relevant line of work concerns the algebraic
structure of unnormalized attention. \citet{henry2025} study the algebraic geometry of lightning
self-attention, characterizing generic fibers of the
parameterization map and deriving dimensions of the associated
function spaces under specified architectural assumptions.
Their results provide a geometric description of the relationship
between network parameters and the functions they represent.
Our work addresses a different algebraic question: rather than
characterizing the fibers or image dimensions of a network
parameterization, we determine the complete graded Lie algebra
generated by the associated attention vector fields. Specifically,
we prove that every positive-degree homogeneous
matrix-valued Gram-polynomial coefficient belongs to this
algebra. The resulting characterization concerns the algebraic
generation of polynomial interactions under iterated vector-field
Lie brackets, rather than the geometry of a fixed-depth
parameterization.

The Gram-polynomial target class is connected to invariant theory
and equivariant function representations. \citet{villar2021} characterize broad classes of orthogonally
equivariant functions in terms of input vectors and scalar
invariants determined by pairwise inner products. This perspective
motivates representations of the form
$F(X)=XP(X^\top X)$ in the polynomial setting. Our Proposition~1
establishes the corresponding Gram representation under
token-space orthogonal or unitary equivariance, without imposing
polynomial regularity. We then investigate which polynomial
coefficients in this representation can be generated by
unnormalized attention heads through iterated Lie brackets,
including the complex setting with Hermitian Gram matrices.

Lie-algebraic methods have also been applied to neural network
expressivity and depth. \citet{tabuada2021} connect universal approximation of deep
residual networks with ensemble controllability, while \citet{li2024} and \citet{cheng2025} develop
dynamical-systems and controllability perspectives on neural
network approximation. More recently, \citet{heo2026} use Lie-algebraic extensions to study
depth-dependent expressivity in parallelizable sequence models.
These works establish the relevance of Lie-theoretic tools to
neural network expressivity. In contrast, we study vector fields
on the matrix input space with coefficients graded by Gram
degree, and establish an exact generation theorem for the
resulting graded Lie algebra. We further convert this algebraic
characterization into exact finite-depth network representations,
rather than an approximation or controllability result for
sequence-processing tasks.

Exact polynomial computation by attention-based architectures
has also been investigated. \citet{fang2022}
show that a specially adapted Transformer can represent arbitrary
scalar polynomials exactly on a bounded input domain, using a
modified attention operation, structured input preprocessing,
and feed-forward components. Their result demonstrates the
computational potential of attention for exact polynomial
evaluation. Our setting differs in both the computational
primitive and the target class: we use standard unnormalized
dot-product attention and construct exact representations of
matrix-valued Gram-polynomial maps
$X\mapsto XP(X^\dagger X)$, without modified maximum-based
attention or nonlinear feed-forward layers. Moreover, we derive
a matching lower bound on the number of attention layers,
establishing the minimum depth within the specified cubic
attention architecture. Higher-order attention mechanisms, such
as the operator studied by \citet{zhang2025},
introduce different polynomial primitives and can therefore
exhibit different degree-growth behavior. Our optimal-depth
result is specific to the cubic attention head considered here
and does not claim optimality across architectures with different
single-layer computational primitives.

A particularly relevant recent work is that of \citet{marcotte2026}, who establish universal
interpolation for deep residual self-attention networks using a
small collection of frozen Gaussian-initialized attention blocks.
Their analysis employs Lie-algebraic rank conditions to show
that, under suitable domain assumptions, two fixed noncausal
softmax attention blocks suffice for universal interpolation at
both continuous and finite depth. This result provides a
complementary perspective on the expressive power of residual
attention through the interaction of depth and Lie brackets.

The distinction from our work lies in both the generating family
and the mathematical object being characterized. Marcotte and
Bruna study the pointwise rank of Lie algebras generated by a
finite collection of fixed attention vector fields, with the goal
of establishing interpolation between finite batches of input
configurations. In contrast, we consider the full parameterized
family of unnormalized attention heads and characterize its
generated Lie algebra at the level of formal Gram-polynomial
coefficients. Our main result establishes equality with the
entire positive-degree graded coefficient space, rather than a
pointwise full-rank condition on a particular domain. We then
use this algebraic completeness result to construct exact
representations of arbitrary matrix-valued Gram-polynomial maps
and derive a matching minimum-depth formula. The two results
therefore address distinct notions of expressivity: universal
interpolation through a fixed collection of attention generators
and exact polynomial generation through the full
attention-head family.

\section{Conclusion}\label{sec:conclusion}

We characterized the formal real Lie algebra generated by
unnormalized attention fields $X\mapsto XA(X^\dagger X)B$.
For real and complex feature spaces with $d\geq2$, it consists
exactly of all positive-degree Gram-polynomial coefficients.
Rank-one flanking matrices suffice, and the dimensions and Hilbert
series of the homogeneous components are explicit. Degree-one
spanning and radial bracket surjectivity provide finite radial Lie
decompositions of every coefficient in this algebra.

These decompositions give exact multi-head residual representations
of arbitrary Gram-polynomial maps. The construction evaluates
products and correction terms in auxiliary feature blocks, with
rank-one heads and a linear output map. For a decomposition into
$J$ words of total length $S$ and maximum length $R_*$, it uses
at most $\lceil\log_3(2R_*+1)\rceil$ attention layers, width
$d(1+2S)$, and $d^2(3S-2J)$ heads in total. Its parameters are
independent of the token count. The preserved input block supplies
$XP(0)$ through the output map, so a nonzero constant coefficient
does not require an additional attention layer.

For a target of Gram degree $R$ whose highest homogeneous component
defines a nonzero field, the minimum attention depth is exactly
$\lceil\log_3(2R+1)\rceil$. The lower bound follows from the state
degree $3^L$ available after $L$ cubic attention layers and holds
for every finite width and head count. When $N\geq d$, every
nonzero formal leading coefficient survives evaluation. When
$N<d$, rank constraints can eliminate formal components, and the
lower bound must use the degree of the realized field.

The result determines optimal depth when width and head count may
grow with the target. The resource bounds depend on the chosen
radial Lie decomposition, and the generation theorem guarantees
finiteness without ensuring a small total length $S$. Finding
shorter decompositions, sharpening width and head-count bounds,
and controlling parameter magnitudes and numerical stability are
natural next questions. Training guarantees and extensions to
normalized, masked, or softmax attention require further analysis
beyond the polynomial architecture studied here.

\bibliography{gram_attention_references}

\end{document}


\renewcommand{\thetable}{S\arabic{table}}
\section*{Additional training diagnostics}

These diagnostics use the structured targets and NMSE definition of
Section~6. Table~\ref{tab:supp:training} retains the $15$ configurations
omitted from the seven-row main table. Together the two tables cover
all $18$ primary configurations and all four continuation endpoints.
No models are retrained and no endpoint is reselected for this presentation.

\paragraph{Protocol.}
Width is $D=4d$. Rank-one heads use $A_h=u_hv_h^\top$ and
$B_h=s_ht_h^\top$; unrestricted heads use free matrices.
The total parameter counts are $4HDL+Dd$ and $2HD^2L+Dd$, respectively.
Gaussian factor and dense initializations are calibrated to residual-to-state
RMS ratios $0.2$ and $0.05$ for $d=10,100$; copied models receive
the calibrated outer products and readout without a second calibration.
For the same-head $d=10$ models at depths two and three, transferring
the explicit construction gives float64 NMSE at most
\mbox{$1.068\times10^{-30}$} on independent inputs.
No corresponding realizability claim is made for the two-head configuration.

The learning-rate grids are
\[
\begin{aligned}
d=10:&\quad \eta\in\{10^{-4},3\times10^{-4},10^{-3},3\times10^{-3}\},\\
d=100:&\quad \eta\in\{3\times10^{-5},10^{-4},3\times10^{-4},10^{-3}\}.
\end{aligned}
\]
Each configuration uses two pilot initializations and $2000$ updates per
candidate; selection minimizes median final validation NMSE on independent
pilot data with the frozen teacher. Primary runs use $8192$ training matrices,
five initializations, $8000$ Adam updates, batch $64$, and gradient clipping
at $10$. All four $d=10,L=2$ configurations continue to $24000$ updates
with unchanged learning rates, optimizer states, and batch sequences.
The continuation is fixed in advance for all four configurations.
Training uses float32 and testing uses float64 on the new $2048$-example
ID holdout, with input seed $930000+d$. Repeated initializations share
one training dataset and mini-batch sequence per dimension.

\begin{table}[t]
\centering
\small
\setlength{\tabcolsep}{4pt}
\renewcommand{\arraystretch}{1.08}
\caption{Additional training configurations omitted from the main table.}
\label{tab:supp:training}
\begin{tabular*}{\linewidth}{@{\extracolsep{\fill}}clclrrr@{}}
\toprule
& & & & & \multicolumn{2}{c}{Median NMSE $\downarrow$} \\
\cmidrule(lr){6-7}
Depth $L$ & Head type & Heads $H$ & Init. & Parameters & Train & ID test \\
\midrule
\multicolumn{7}{@{}l}{\textbf{A. $d=10$, $D=40$; 8,000 updates}} \\
\addlinespace[2pt]
1 & Rank-one & 40 & Factor & 6\,800 & $0.6414\phantom{00}$ & $0.6574\phantom{00}$ \\
 & Unrestricted & 40 & Copied & 128\,400 & $0.6369\phantom{00}$ & $0.6605\phantom{00}$ \\
 & Unrestricted & 40 & Dense & 128\,400 & $0.6374\phantom{00}$ & $0.6615\phantom{00}$ \\
 & Unrestricted & 2 & Dense & 6\,800 & $0.9006\phantom{00}$ & $0.9122\phantom{00}$ \\
\addlinespace[4pt]
2 & Unrestricted & 40 & Dense & 256\,400 & $0.01858\phantom{0}$ & $0.02051\phantom{0}$ \\
\addlinespace[4pt]
3 & Rank-one & 40 & Factor & 19\,600 & $0.005649$ & $0.005766$ \\
 & Unrestricted & 40 & Copied & 384\,400 & $0.03018\phantom{0}$ & $0.02961\phantom{0}$ \\
 & Unrestricted & 40 & Dense & 384\,400 & $0.02900\phantom{0}$ & $0.03617\phantom{0}$ \\
 & Unrestricted & 2 & Dense & 19\,600 & $0.2797\phantom{00}$ & $0.3058\phantom{00}$ \\
\addlinespace[2pt]
\midrule
\multicolumn{7}{@{}l}{\textbf{B. $d=100$, $D=400$; 8,000 updates}} \\
\addlinespace[2pt]
1 & Rank-one & 400 & Factor & 680\,000 & $0.6256\phantom{00}$ & $0.8765\phantom{00}$ \\
 & Unrestricted & 2 & Dense & 680\,000 & $0.9606\phantom{00}$ & $0.9656\phantom{00}$ \\
\addlinespace[2pt]
\midrule
\multicolumn{7}{@{}l}{\textbf{C. $d=10$, $D=40$, $L=2$; 24,000 updates}} \\
\addlinespace[2pt]
2 & Rank-one & 40 & Factor & 13\,200 & $0.003149$ & $0.003120$ \\
 & Unrestricted & 40 & Copied & 256\,400 & $0.008947$ & $0.009267$ \\
 & Unrestricted & 40 & Dense & 256\,400 & $0.01355\phantom{0}$ & $0.01465\phantom{0}$ \\
 & Unrestricted & 2 & Dense & 13\,200 & $0.5106\phantom{00}$ & $0.5396\phantom{00}$ \\
\bottomrule
\end{tabular*}
\par\smallskip
\begin{minipage}{\linewidth}
\footnotesize
Medians across five initializations sharing 8,192 training examples and the mini-batch sequence per dimension; testing uses a newly frozen 2,048-example ID holdout (seed $930000+d$). Factor: Gaussian factors. Copied: outer products and readout of the calibrated paired rank-one initialization, matching its initial function to floating-point precision. Dense: Gaussian dense matrices. Each configuration selects its learning rate independently with the same four-rate, two-initialization, 2,000-update validation budget. A and B use the fixed 8,000-update endpoint; C continues the same optimizer and mini-batch state to 24,000 updates without reselection. Training NMSE uses float32; testing uses float64. Same-head controls are at $d=10$ only. Counts include the readout; equal updates do not imply equal computation.
\end{minipage}
\end{table}

\paragraph{Structure-given readout fitting.}
A fixed two-layer rank-one body of width $6d$, with $4d$ heads per layer,
generates $X_i$, $X_iG_{ii}$, $X_iG_{kk}$, $X_iG_{ik}$,
$X_iG_{ii}G_{kk}$, and $X_iG_{ik}^2$.
Its entire $6d\times d$ readout is fitted by float64 least squares using
the same float32 training labels as end-to-end learning; target coefficients
are not supplied. On the original $2048$-example ID holdout
(input seed $310000+d$), test NMSE is
\mbox{$1.261\times10^{-18}$} and \mbox{$5.836\times10^{-19}$} for $d=10,100$.
This control uses supplied monomial and neighbor structure, a different
width, and a different solver. It is a diagnostic distinct from
unknown-structure random-initialization training and from the newly frozen
holdout used in the main training comparison.

\paragraph{Interpretation.}
The one-layer training errors are not best-approximation lower bounds;
the depth obstruction follows from the degree argument in the main text.
Longer training lowers the four median ID errors at the fixed continuation
endpoint, while the validation trajectories are nonmonotonic.
Short pilots do not establish globally optimal hyperparameters.
The records concern one structured real target and one fixed training
dataset per dimension, and do not establish general rank-one superiority
or statistical guarantees for arbitrary Gram polynomials.